\documentclass[sigconf,nonacm,balance=false]{acmart}

\usepackage{amsmath}
\usepackage{booktabs}
\usepackage{caption}
\usepackage{enumitem}
\usepackage{graphicx}
\usepackage{multirow}
\usepackage{tabularray}
\usepackage{url}
\usepackage{xcolor}
\usepackage{float}
\makeatletter
\let\UrbanAtlasOriginalStartSection\@startsection
\def\@startsection#1#2#3#4#5#6{%
  \@tempskipa=#4\relax
  \edef\UrbanAtlasHeadingBeforeSkip{\the\dimexpr\@tempskipa\relax}%
  \UrbanAtlasOriginalStartSection{#1}{#2}{#3}{\UrbanAtlasHeadingBeforeSkip}{#5}{#6}%
}
\makeatother
\ifdefined\symbf
  \renewcommand{\boldsymbol}[1]{\symbf{#1}}
\fi

\UseTblrLibrary{booktabs}
\DefTblrTemplate{caption-tag}{default}{Table}
\DefTblrTemplate{caption-sep}{default}{: }
\DefTblrTemplate{caption-text}{default}{\small\insertcaption}
\SetTblrInner{rowsep=2pt, colsep=4pt, font=\footnotesize}

\setcopyright{none}
\hypersetup{hidelinks}

\title{UrbanAtlas: An Agentic Vision-Language Model for Spatio-Temporal Reasoning in Dynamic Urban Sensing}

\author{Tianhui Liu}
\authornote{These authors contributed equally.}
\affiliation{%
  \department{Information Hub}
  \institution{The Hong Kong University of Science and Technology (Guangzhou)}
  \city{Guangzhou}
  \country{China}
}

\author{Hetian Pang}
\authornotemark[1]
\affiliation{%
  \department{Department of Electronic Engineering, BNRist}
  \institution{Tsinghua University}
  \city{Beijing}
  \country{China}
}

\author{Xin Zhang}
\affiliation{%
  \department{Department of Electronic Engineering, BNRist}
  \institution{Tsinghua University}
  \city{Beijing}
  \country{China}
}

\author{Hongyuan Su}
\affiliation{%
  \department{Department of Electronic Engineering, BNRist}
  \institution{Tsinghua University}
  \city{Beijing}
  \country{China}
}

\author{Jie Feng}
\authornote{Corresponding authors.}
\affiliation{%
  \institution{Zhongguancun Academy}
  \city{Beijing}
  \country{China}
}
\affiliation{%
  \institution{Zhongguancun Institute of Artificial Intelligence}
  \city{Beijing}
  \country{China}
}

\author{Yong Li}
\authornotemark[2]
\affiliation{%
  \department{Department of Electronic Engineering, BNRist}
  \institution{Tsinghua University}
  \city{Beijing}
  \country{China}
}

\author{Pan Hui}
\authornotemark[2]
\affiliation{%
  \department{Information Hub}
  \institution{The Hong Kong University of Science and Technology (Guangzhou)}
  \city{Guangzhou}
  \country{China}
}

\renewcommand{\shortauthors}{Tianhui Liu et al.}

\input{author_block}

\begin{document}
\begin{abstract}
Cities continuously evolve across space and time, yet existing urban vision-language models mainly focus on static perception, single-time socioeconomic prediction, or isolated change understanding. This leaves dynamic urban sensing, which requires jointly reasoning over locations, temporal evolution, visual perspectives, and socioeconomic signals, largely underexplored. We introduce \textbf{UrbanAtlas}, an 8B agentic vision-language model for spatio-temporal reasoning in dynamic urban sensing. We first construct a large-scale Spatio-Temporal Sensing Dataset spanning satellite, street-view, and cross-view observations, with five task families covering socioeconomic reasoning, temporal evolution, spatial localization and correspondence, spatial ordering, and auxiliary visual reasoning. We then formulate these heterogeneous tasks as an agentic reasoning process with virtual tools, enabling the model to select and execute task-relevant reasoning operations and produce structured intermediate trajectories before reaching the final answer. To optimize such reasoning behaviors, we propose a Dynamic Process-Aware reward that jointly evaluates tool use, intermediate reasoning, output structure, and answer accuracy, while dynamically allocating credit across reward components and reasoning steps. Experiments show that UrbanAtlas achieves the strongest overall performance among all evaluated models, with an accuracy of 0.608 across the 12 evaluation settings, outperforming its Qwen3-VL-8B base model by 35.9\%. UrbanAtlas further exhibits strong transfer to unseen cities and zero-shot generalization to external urban benchmarks, demonstrating the effectiveness of agentic, structured, and process-aware reasoning for dynamic urban sensing.
\end{abstract}

\maketitle

\section{Introduction}
Cities are dynamic systems whose physical environments, human activities, and socioeconomic conditions continuously evolve across space and time. Understanding such dynamics is fundamental to a wide range of urban applications, including development monitoring, infrastructure planning, and environmental assessment. With the increasing availability of satellite and street-view imagery, visual observations provide a scalable means of sensing cities from complementary perspectives: satellite imagery captures large-scale urban morphology and land-cover evolution, while street-view imagery reveals fine-grained changes in buildings, storefronts, vegetation, and public facilities. Effectively exploiting these data requires models that can jointly reason about \emph{where} an observation is located, \emph{how} an urban environment changes over time, and \emph{what} these changes imply about the underlying socioeconomic state.

Recent large vision-language models (LVLMs) have demonstrated strong capabilities in general visual perception and multimodal reasoning, motivating growing interest in their application to urban environments. Existing studies have evaluated or adapted foundation models for urban geolocation~\cite{li2026recognition}, cross-view understanding~\cite{xu2026citycube}, spatial reasoning~\cite{feng2025citygpt,feng2025urbanllava}, region profiling~\cite{hao2025urbanvlp,yan2024urbanclip,chen2024profiling}, and socioeconomic indicator prediction~\cite{liu2025citylens,liu2025cityrise}. However, most existing approaches treat urban observations as static snapshots or formulate urban sensing as direct prediction from a single image. Recent efforts have begun to explore urban dynamics through bi-temporal change detection~\cite{xuan2025dynamicvl}, change captioning~\cite{he2026urbanfeel}, and temporal question answering~\cite{xi2026urbanwell}, but typically focus on individual aspects of temporal understanding. A broader formulation that jointly captures socioeconomic variation, temporal evolution, spatial relations, and cross-view correspondence remains underexplored.

Beyond task coverage, dynamic urban sensing also poses a challenge in how models reason over complex visual evidence. Relevant information is often distributed across locations, time periods, and viewing perspectives, requiring models to integrate multiple observations and derive intermediate conclusions before reaching a decision. Recent advances in agentic reasoning~\cite{yao2022react,yao2023tree,guo2025deepseek} have demonstrated the potential of allowing models to plan and execute multi-step reasoning processes. However, this paradigm has received limited attention in urban sensing. CityRiSE~\cite{liu2025cityrise} takes an initial step by using keyword-based rewards to encourage informative reasoning content, but its reasoning process remains implicitly represented. A general mechanism for explicitly representing and organizing task-relevant reasoning operations across urban sensing problems is still lacking.
A further challenge lies in how such reasoning processes are supervised during training. Existing training objectives often emphasize final-answer correctness, offering limited supervision over the intermediate decisions that lead to the answer. As a result, models receive little feedback on whether individual reasoning steps are meaningful or whether the overall reasoning trajectory is reliable. Moreover, the usefulness of different supervision signals may change as training progresses, making a fixed reward design less effective in the optimization process.

\begin{figure*}[t]
    \centering
    \includegraphics[width=0.96\linewidth]{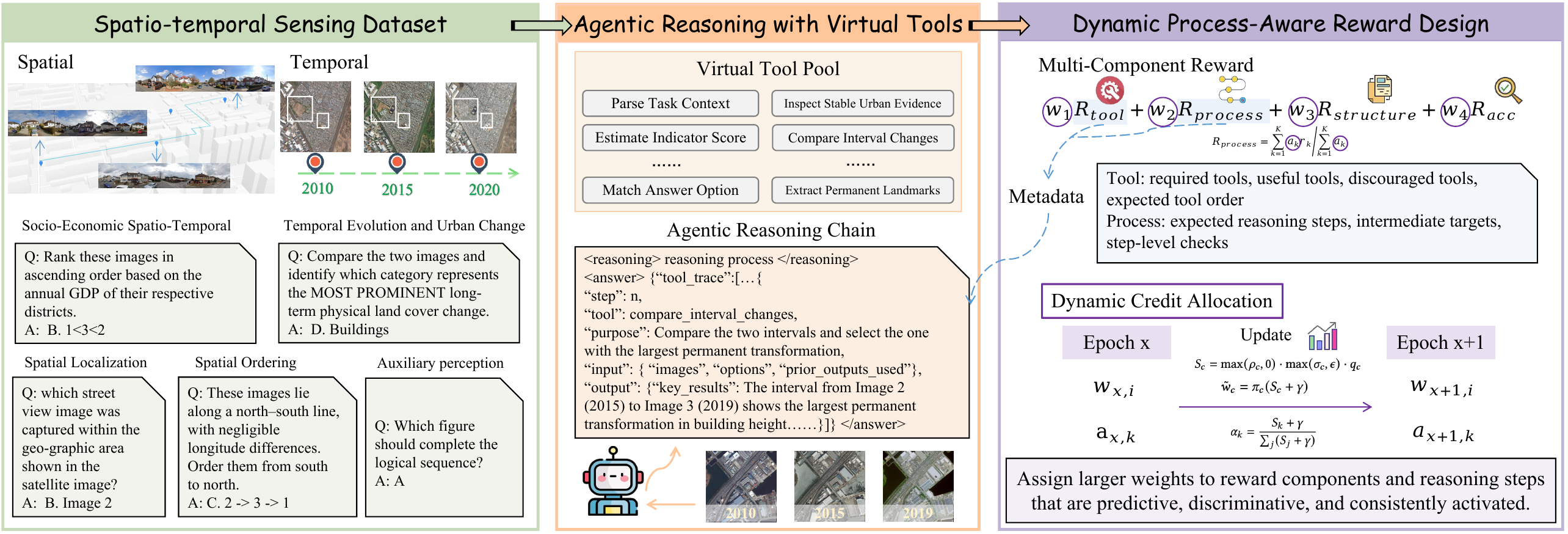}
    \caption{
Framework of UrbanAtlas. UrbanAtlas constructs a spatio-temporal sensing dataset covering satellite, street-view, and cross-view urban reasoning tasks, equips the model with agentic reasoning trajectories through virtual tools, and optimizes it with a dynamic process-aware reward design.}
    \label{fig:framework}
\end{figure*}
To address these challenges, we introduce \textbf{UrbanAtlas}, an agentic vision-language model for spatio-temporal reasoning in dynamic urban sensing. We first construct a large-scale Spatio-Temporal Sensing Dataset spanning satellite, street-view, and cross-view observations, with five task families covering socioeconomic reasoning, temporal evolution, spatial localization and correspondence, spatial ordering, and auxiliary visual reasoning. This formulation extends dynamic urban sensing beyond isolated change understanding toward a broader range of spatial, temporal, cross-view, and socioeconomic reasoning problems. We then formulate these heterogeneous tasks as a unified agentic reasoning process with a virtual tool pool, where the model selects and organizes task-relevant reasoning operations to produce evidence-grounded intermediate results before reaching the final answer. Finally, we optimize UrbanAtlas with a Dynamic Process-Aware reward based on GRPO, which jointly evaluates output structure, tool-use policy, intermediate reasoning, and answer accuracy, while dynamically allocating credit across reward components and reasoning steps according to their empirical effectiveness during training. 

Our main contributions are summarized as follows:
\begin{itemize}[leftmargin=1.5em,itemsep=0pt,parsep=0.2em,topsep=0.0em,partopsep=0.0em]
\item We first introduce \textbf{UrbanAtlas}, an agentic LVLM that unifies spatial, temporal, cross-view, and socioeconomic reasoning for dynamic urban sensing.
\item We construct a large-scale Spatio-Temporal Sensing Dataset with five task families spanning satellite, street-view, and cross-view observations, covering urban change understanding, socioeconomic reasoning, localization, correspondence, and relational reasoning.
\item We formulate urban sensing as an agentic reasoning process with virtual tools, enabling the model to plan task-specific reasoning operations and produce structured, interpretable intermediate trajectories without relying on external information.
\item We propose a dynamic process-aware reward framework that jointly supervises structure, tool selection, intermediate reasoning, and answer accuracy, while adaptively allocating credit according to the empirical usefulness of learning signals.
\item Extensive experiments demonstrate the effectiveness of UrbanAtlas and provide analysis of its reasoning generalization, tool-use behavior, and performance across heterogeneous urban sensing tasks. The code and datasets will be released upon publication.
\end{itemize}

\section{Methods}
\label{sec:methods}
\subsection{Spatio-temporal Sensing Dataset}
Human understanding of cities integrates spatial, temporal, and viewing perspectives. Inspired by this multidimensional perception, we construct the Spatio-Temporal Sensing Dataset to capture urban variation across locations, time, and satellite and street-view perspectives. 
The composition of our Spatio-Temporal Sensing Training Dataset is presented in Figure~\ref{fig:data_composition} in the Appendix.
\paragraph{Socio-Economic Spatio-Temporal Reasoning}
This task family connects satellite-only and street-view-only observations with socio-economic indicators: GDP, population, building height, and house price. Training cities span Africa (Cape Town), Europe (Birmingham, Liverpool, London, Moscow), North America (Chicago, New York), Asia (Tokyo), and Oceania (Sydney), covering different urban forms and development contexts.
We define five tasks. \textit{Pairwise indicator comparison} identifies the higher or lower indicator value between two images of one location across years. \textit{Multi-image indicator ranking} orders images by indicator value across years at one location or across locations within one year.
\textit{Extreme-value selection} identifies the image with the highest or lowest indicator value.
\textit{Key-change interval identification} identifies the interval of greatest change in a multi-year sequence from one location. \textit{Change-ratio estimation} estimates the indicator's relative change between two temporal observations of one area.
\paragraph{Temporal Evolution and Urban Change Understanding}
This task family examines how the same urban area changes over time in satellite-only and street-view-only observations, focusing on physical evolution rather than socio-economic indicators.
We define three tasks. \textit{Temporal sequence reconstruction} orders shuffled images of the same place using persistent changes such as urban expansion, infrastructure upgrades, and construction. \textit{Temporal state verification} identifies the authentic state at an unobserved future time or an intermediate time between reference observations.
\textit{Urban change category recognition} identifies the dominant permanent change between two observations. Satellite categories cover land-cover transformations involving buildings, water, vegetation, and non-vegetated surfaces. Street-view categories cover buildings and construction, roads and infrastructure, storefronts, vegetation, and street furniture or public facilities. These tasks address chronological ordering, state interpolation or extrapolation, and semantic change interpretation.
\paragraph{Spatial Localization and Place Correspondence}
This task family localizes urban observations and determines whether they depict the same place across satellite-only, street-view-only, and cross-view settings.
We define four tasks. \textit{City-level geolocation} predicts the city of a satellite or street-view image from visual cues.
\textit{Same-place correspondence} identifies candidates matching an anchor: same-region verification matches satellite images covering the exact same region within a city, while same-location verification matches street views captured at the same ground-level location.
\textit{Cross-view localization} selects the street-view candidate captured within a satellite tile. It aligns overhead evidence with ground-level cues, including road orientation, building density, urban layout, and vegetation. These tasks combine city-level localization, place-level correspondence, and cross-view alignment.
\paragraph{Spatial Ordering and Relational Reasoning}
This task family infers spatial order and relational consistency among urban observations from visual evidence in satellite-only and street-view-only settings.
We define three tasks. \textit{Latitude-based spatial ordering} sorts three Northern Hemisphere street views from south to north with negligible longitudinal differences, using cues such as building styles, roads, and vegetation.
\textit{Trajectory sequence ordering} reconstructs the sequence of five shuffled street views along a street segment using continuity in roads, storefronts, and street furniture.
\textit{Spatial outlier detection} identifies the geographically distant image among three observations, where two depict the same city or nearby area. It operates at city scale for satellite imagery and city and area scales for street views, using pairwise visual similarity rather than absolute location. These tasks recover geographic order, reconstruct trajectories, and assess spatial consistency.
\paragraph{Auxiliary Perception and Pattern Reasoning}
Auxiliary perception and pattern reasoning complements the urban spatio-temporal tasks with general visual reasoning instances. It includes object counting~\cite{paiss2023countbench} and visual pattern completion~\cite{leng2025mmr1}, which require basic perception, counting, structural comparison, and rule induction. These tasks broaden the reasoning curriculum by encouraging models to follow visual evidence, decompose image content, and produce verifiable answers, thereby supporting the more complex spatial and temporal reasoning tasks.
\paragraph{Evaluation Data}
For the main evaluation, we construct a test set covering six representative tasks from the training taxonomy, spanning socio-economic reasoning and temporal urban understanding. Each task is evaluated separately on street-view and satellite imagery, resulting in 12 evaluation settings. For each modality, the test set contains 200 cases for \textit{pairwise indicator comparison}, \textit{multi-image indicator ranking}, \textit{change-ratio estimation}, and \textit{key-change interval identification}, 100 cases for \textit{temporal state verification}, and 50 cases for \textit{urban change category recognition}. This yields 950 cases per modality and 1,900 cases in total. The evaluation set covers both ground-level and overhead observations and serves as the test set for the performance comparison.
\subsection{Agentic Reasoning with Virtual Tools}
We formulate urban spatio-temporal reasoning as an agentic decision process mediated by virtual tools. Unlike Chain-of-Thought (CoT) prompting, which primarily elicits intermediate steps through natural-language reasoning, our framework provides a predefined pool of virtual reasoning tools from which the model autonomously selects and organizes relevant operations. This also differs from API-based tool use, where the execution of a selected function or service is delegated to an external tool that returns its output. Our virtual tools do not invoke external APIs or access hidden information; instead, they specify reasoning operations that the model must perform itself through visual interpretation and report as intermediate results. Thus, the model is responsible not only for deciding which operations to perform and in what order, but also for carrying out these operations, integrating reasoning planning and execution within the model itself.  Given a task, the model identifies its goal, selects useful tools from the pool, determines their execution order, and produces intermediate conclusions before reaching an answer. Different tasks naturally induce different tool-use trajectories. For example, socio-economic reasoning involves evidence inspection and indicator comparison, while temporal evolution requires chronological inference and change analysis. This unified action space allows the model to adapt its reasoning process to heterogeneous urban sensing tasks.

To provide explicit supervision for such reasoning, we construct task-specific metadata for each training instance to describe an appropriate reasoning trajectory. The metadata specifies the expected tool-use policy, including required, useful, and discouraged tools and their preferred execution order, together with expected reasoning steps, intermediate targets, step-level checks, and the final answer. Based on this metadata, the model produces a structured reasoning trace recording the selected tools, their purposes, inputs, and intermediate outputs. Rather than merely generating a free-form explanation, the model learns to plan and execute explicit reasoning operations over visual evidence and map the resulting conclusions to a verifiable answer. Training on these tool-structured trajectories encourages more deliberate visual reasoning and improves the model's ability to decompose complex spatio-temporal tasks into interpretable decision steps.

\subsection{Dynamic Process-Aware Reward Design}
We optimize the model with GRPO, where each training prompt is paired with multiple sampled responses and the policy is updated according to their relative rewards. Since urban spatio-temporal sensing involves heterogeneous task types and diverse reasoning behaviors, we design a dynamic process-aware reward framework that combines \textit{multi-component reward} and \textit{dynamic credit allocation}. The multi-component reward evaluates structural validity, tool-use policy, intermediate reasoning process, and final-answer accuracy, while dynamic credit allocation adjusts the contribution of reward components and reasoning steps according to their empirical reliability during training. This design encourages the model not only to produce correct answers, but also to follow compact, task-relevant, and evidence-grounded reasoning trajectories.
\paragraph{Multi-Component Reward}
To train models for agentic urban reasoning, the reward should not only evaluate whether the final answer is correct, but also whether the model follows a meaningful reasoning process. We therefore design a process-aware reward composed of four components: \textit{structure}, \textit{tool policy}, \textit{process}, and \textit{accuracy}. 
Given a model response $y$, task type $\tau$, ground-truth answer $a^\ast$, and the predefined tool-use steps and intermediate targets $m$, the overall reward is computed as
\begin{equation}
\begin{aligned}
R(y,\tau,m,a^\ast)
&=\frac{\sum_{i\in\mathcal{C}} w_i R_i(y,\tau,m,a^\ast)}
{\sum_{i\in\mathcal{C}} w_i},\\
\mathcal{C}&=\{\mathrm{str},\mathrm{tool},\mathrm{proc},\mathrm{acc}\}.
\end{aligned}
\end{equation}
Here, $R_{\mathrm{str}}$, $R_{\mathrm{tool}}$, $R_{\mathrm{proc}}$, and $R_{\mathrm{acc}}$ denote the structure, tool-policy, process, and accuracy rewards, respectively.

The \textit{structure} reward $R_{\mathrm{str}}$ checks whether the model follows the required response format. A valid response should contain a reasoning field, a parseable answer object, a tool trace, and a final-answer field. This component encourages the model to produce outputs that can be reliably parsed and evaluated.

The \textit{tool policy} reward $R_{\mathrm{tool}}$ evaluates whether the model selects an appropriate tool-use path for the given task. Each task is associated with a predefined tool policy $m_{\mathrm{tool}}$, which specifies required tools $\mathcal{T}_{\mathrm{req}}$, useful tools $\mathcal{T}_{\mathrm{use}}$, discouraged tools $\mathcal{T}_{\mathrm{disc}}$, and a maximum reasonable number of tool calls. Given the model-selected tool sequence $\hat{\mathcal{T}}$, we compute
\begin{equation}
R_{\mathrm{tool}}=0.45C_{\mathrm{req}}+0.20O_{\mathrm{tool}}+0.15P_{\mathrm{disc}}+0.10U_{\mathrm{over}}+0.10Q_{\mathrm{rel}}.
\end{equation}
Here, $C_{\mathrm{req}}$ measures the coverage of $\mathcal{T}_{\mathrm{req}}$ in $\hat{\mathcal{T}}$, $O_{\mathrm{tool}}$ measures whether the required tools appear in the expected order, $P_{\mathrm{disc}}$ penalizes tools from $\mathcal{T}_{\mathrm{disc}}$, $U_{\mathrm{over}}$ penalizes tool sequences that exceed the maximum reasonable length, and $Q_{\mathrm{rel}}$ measures the proportion of selected tools that belong to $\mathcal{T}_{\mathrm{req}}\cup\mathcal{T}_{\mathrm{use}}$. The discouraged-tool and overuse penalties prevent the model from naively invoking all available tools instead of selecting a task-relevant reasoning path.

The \textit{process} reward $R_{\mathrm{proc}}$ evaluates the intermediate reasoning results produced by the virtual tools. Each task instance contains predefined reasoning steps and expected intermediate targets in $m$. For $K$ expected reasoning steps, we compute
\begin{equation}
R_{\mathrm{proc}}=\frac{\sum_{k=1}^{K}\alpha_k r_k}{\sum_{k=1}^{K}\alpha_k},
\end{equation}
where $r_k$ is the score of the $k$-th step and $\alpha_k$ is its step weight. When both target matching and visual-evidence checks are available, the step score is computed as
\begin{equation}
r_k=0.7r^{\mathrm{target}}_k+0.3r^{\mathrm{check}}_k.
\end{equation}
Here, $r^{\mathrm{target}}_k$ measures whether the intermediate output matches the expected result, such as a ranking, temporal order, or key-change interval. The term $r^{\mathrm{check}}_k$ measures whether the reasoning covers required stable visual evidence while avoiding transient visual factors.

The \textit{accuracy} reward $R_{\mathrm{acc}}$ evaluates the final answer against the ground truth:
\begin{equation}
R_{\mathrm{acc}}(y,a^\ast)=\mathbb{I}[\hat{a}=a^\ast],
\end{equation}
where $\hat{a}$ is extracted from the final-answer field. For numerical outputs, we use a smooth exponential Huber reward~\cite{liu2025cityrise}:
\begin{equation}
R_{\mathrm{num}}(\hat{a},a^\ast)=\exp\left(-\lambda \mathcal{L}_{\delta}(\hat{a}-a^\ast)\right),
\end{equation}
which provides partial credit for predictions that are close to the ground truth.

\paragraph{Dynamic Credit Allocation}
Different task types rely on different reasoning patterns, and the usefulness of each reward component can change during training. We therefore introduce dynamic credit allocation to adapt the component weights and step weights based on validation rollouts. This mechanism allows the reward function to emphasize components that provide reliable learning signals for the current model, while maintaining final-answer correctness as the primary objective.

At each update epoch, the trainer samples validation prompts and generates multiple rollouts with the current policy. Each rollout is scored by the reward function, producing component-level scores for \textit{structure}, \textit{tool policy}, \textit{process}, and \textit{accuracy}. For each reward component $c$, we estimate its signal strength as
\begin{equation}
S_c =
\max(\rho_c,0)
\cdot
\max(\sigma_c,\epsilon)
\cdot
q_c,
\end{equation}
where $\rho_c$ is the Pearson correlation between component $c$ and final-answer accuracy, $\sigma_c$ is the standard deviation of the component score, $q_c$ is the non-zero coverage rate, and $\epsilon$ is a minimum variance constant. The unnormalized component weight is then computed as
\begin{equation}
\tilde{w}_c = \pi_c(S_c+\gamma),
\end{equation}
where $\pi_c$ is a prior weight and $\gamma$ is a floor signal that prevents low-frequency components from collapsing to zero.

The resulting weights are normalized and constrained by component-specific floors and caps:
\begin{equation}
w_c = \mathrm{NormalizeAndConstrain}(\tilde{w}_c).
\end{equation}
In our implementation, the final-answer accuracy weight is bounded within a predefined range, while structure, tool-policy, and process rewards retain non-zero weights. This design prevents the reward from degenerating into pure answer matching, while still keeping correctness as the dominant training signal.

We apply the same idea to process-step weights. For each task type, validation rollouts provide step-level scores for the expected virtual-tool reasoning steps. The weight of each step is determined by its signal strength:
\begin{equation}
\alpha_k=\frac{S_k+\gamma}{\sum_j (S_j+\gamma)}.
\end{equation}
\begin{table*}[t]
\centering
\caption{Overall performance comparison across spatio-temporal sensing tasks. 
The best results are shown in bold, and the second-best results are underlined.}
\label{tab:overall_performance}
\resizebox{\textwidth}{!}{
\begin{tabular}{lcccccccccccc}
\toprule
\multirow{2}{*}{Model}
& \multicolumn{2}{c}{Pairwise Comp.}
& \multicolumn{2}{c}{Multi Ranking}
& \multicolumn{2}{c}{Change-ratio}
& \multicolumn{2}{c}{Key Interval}
& \multicolumn{2}{c}{Temporal State}
& \multicolumn{2}{c}{Change Category} \\
\cmidrule(lr){2-3}
\cmidrule(lr){4-5}
\cmidrule(lr){6-7}
\cmidrule(lr){8-9}
\cmidrule(lr){10-11}
\cmidrule(lr){12-13}
& STV & SAT
& STV & SAT
& STV & SAT
& STV & SAT
& STV & SAT
& STV & SAT \\
\midrule

Qwen3-VL-8B
& 0.665 & 0.610
& 0.395 & 0.400
& 0.350 & 0.165
& 0.445 & \underline{0.480}
& 0.550 & 0.470
& 0.500 & 0.420 \\

Qwen3.5-9B
& 0.585 & 0.385
& 0.380 & 0.455
& 0.255 & 0.225
& 0.410 & 0.380
& 0.480 & \underline{0.520}& 0.440 & 0.300 \\

Qwen3.5-27B
& \underline{0.705}& 0.440
& 0.415 & 0.520
& 0.560 & 0.560
& 0.435 & 0.290
& 0.370 & 0.260
& 0.540 & 0.360 \\

\midrule
MiniMax-M3
& 0.660 & 0.475
& 0.410 & \textbf{0.560}
& 0.650 & 0.525
& 0.460 & 0.455
& 0.440 & 0.450
& \underline{0.740} & \textbf{0.640} \\

GPT-5.4-mini
& 0.700& 0.500
& \underline{0.420} & \underline{0.530}
& \underline{0.690} & \textbf{0.710}
& 0.485 & 0.420
& 0.630 & 0.500& \textbf{0.760} & 0.380 \\

\midrule

UrbanMLLM-13B& 0.000 & 0.000
& 0.240 & 0.215
& 0.500 & 0.295
& \textbf{0.550} & 0.305
& 0.360 & 0.000
& 0.300 & 0.300 \\

CityRiSE-7B& 0.625 & \underline{0.625}
& 0.400 & \underline{0.490}
& 0.535 & 0.555
& \underline{0.490} & 0.405
& 0.630 & 0.460
& 0.620 & \underline{0.620} \\

\midrule

\textbf{UrbanAtlas-8B}
& \textbf{0.725} & \textbf{0.740}
& \textbf{0.440} & 0.470
& \textbf{0.740} & \underline{0.685}
& \underline{0.490} & \textbf{0.540}
& \textbf{0.680} & \textbf{0.600}
& 0.640 & 0.580 \\

vs. Qwen3-VL-8B
& +9.0\% & +21.3\%
& +11.4\% & +17.5\%
& +111.4\% & +315.2\%
& +10.1\% & +12.5\%
& +23.6\% & +27.7\%
& +28.0\% & +38.1\% \\

\bottomrule
\end{tabular}
}
\end{table*}

The calibrated component and step weights are written to a hot-loadable reward configuration file and used in subsequent training. As training progresses, this dynamic credit allocation adapts the reward to different task types and model behaviors, assigning credit to the reasoning components that are most informative for improving agentic urban visual reasoning.

\section{Experiments}
\subsection{Settings}
\paragraph{Evaluation Metrics}
All evaluation tasks are formulated as multiple-choice questions. We use accuracy as the evaluation metric for all task settings, defined as the proportion of samples for which the model selects the correct answer.
\paragraph{LVLM Baselines}
We adopt Qwen3-VL-8B as the base model of UrbanAtlas. We evaluate UrbanAtlas against a diverse set of baselines spanning open-source, proprietary, and urban-domain LVLMs. The open-source baselines include Qwen3-VL-8B~\cite{bai2025qwen3}, Qwen3.5-9B/27B~\cite{qwen3.5}. The proprietary baselines include MiniMax-M3~\cite{lai2026minimax} and GPT-5.4-mini~\cite{gpt5.4}. We further include UrbanMLLM-13B~\cite{zhang2025urbanmllm} and CityRiSE-7B~\cite{liu2025cityrise} as domain-specific baselines.
\subsection{Overall Performance }

Table~\ref{tab:overall_performance} presents the overall comparison between UrbanAtlas and a diverse set of open-source, urban-specific, and proprietary LVLMs. Despite having only 8B parameters, UrbanAtlas achieves the strongest performance among all evaluated models, with an overall accuracy of 0.608 across the 12 evaluation settings.
Compared with its base model, Qwen3-VL-8B, UrbanAtlas improves the overall accuracy by 35.9\%, with gains consistently observed across all evaluation settings. These improvements demonstrate the effectiveness of our training framework, which combines the diverse Spatio-Temporal Sensing Dataset with virtual-tool-guided reasoning and dynamic process-aware reward optimization. With these designs, a compact 8B model can achieve performance beyond substantially larger general-purpose proprietary models.
We note that UrbanMLLM-13B obtains zero accuracy in several settings. As a model trained with supervised fine-tuning, it exhibits strong task-specific response patterns learned from its original training data and sometimes fails to follow the formulations of previously unseen tasks, producing responses that do not correspond to the required answer choices.

UrbanAtlas maintains strong performance across both street-view and satellite imagery, demonstrating its ability to reason about urban dynamics from complementary visual perspectives. It achieves an overall accuracy of 0.609 on STV tasks and 0.606 on SAT tasks, corresponding to substantial improvements of 28.4\% and 44.4\% over Qwen3-VL-8B, respectively. Such balanced performance is notable because the two perspectives capture urban environments at substantially different visual scales. Street-view imagery provides fine-grained observations of streetscapes and local built environments, whereas satellite imagery captures large-scale urban morphology and spatial structure. The consistent gains across both perspectives demonstrate that UrbanAtlas effectively learns spatio-temporal urban reasoning from heterogeneous visual observations and captures urban dynamics across spatial scales and viewpoints.
\begin{figure}[htbp]
    \centering
    \includegraphics[width=0.99\linewidth]{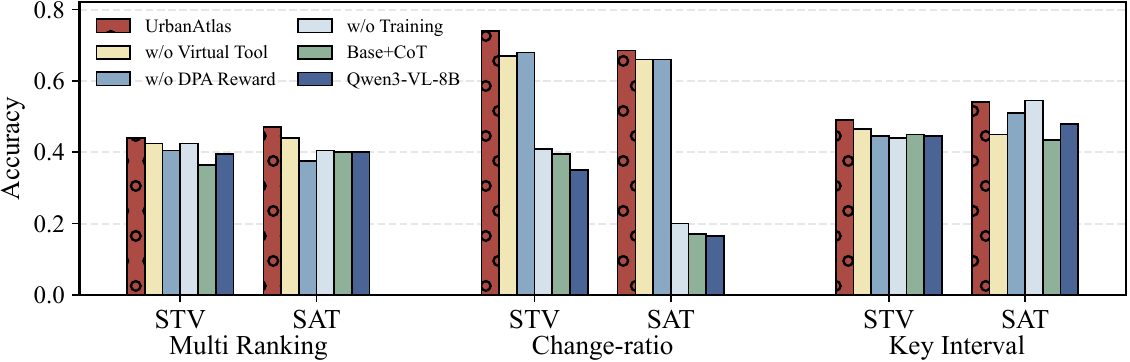}
    \caption{Performance of UrbanAtlas under different reasoning and training configurations on representative tasks.}
    \label{fig:tool_reward_ablation}
\end{figure}
\begin{figure}[htbp]
    \centering
    \includegraphics[width=0.99\linewidth]{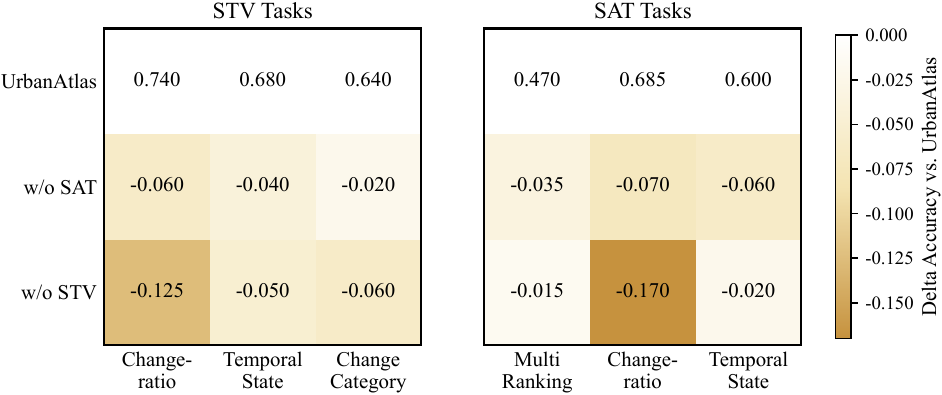}
    \caption{Accuracy of the full UrbanAtlas and performance changes ($\Delta$) after removing satellite or street-view training data across representative STV and SAT tasks. Darker cells indicate larger degradation relative to the full model.}
    \label{fig:sat_stv_ablation}
\end{figure}
\begin{figure}[htbp]
    \centering
    \includegraphics[width=1\linewidth]{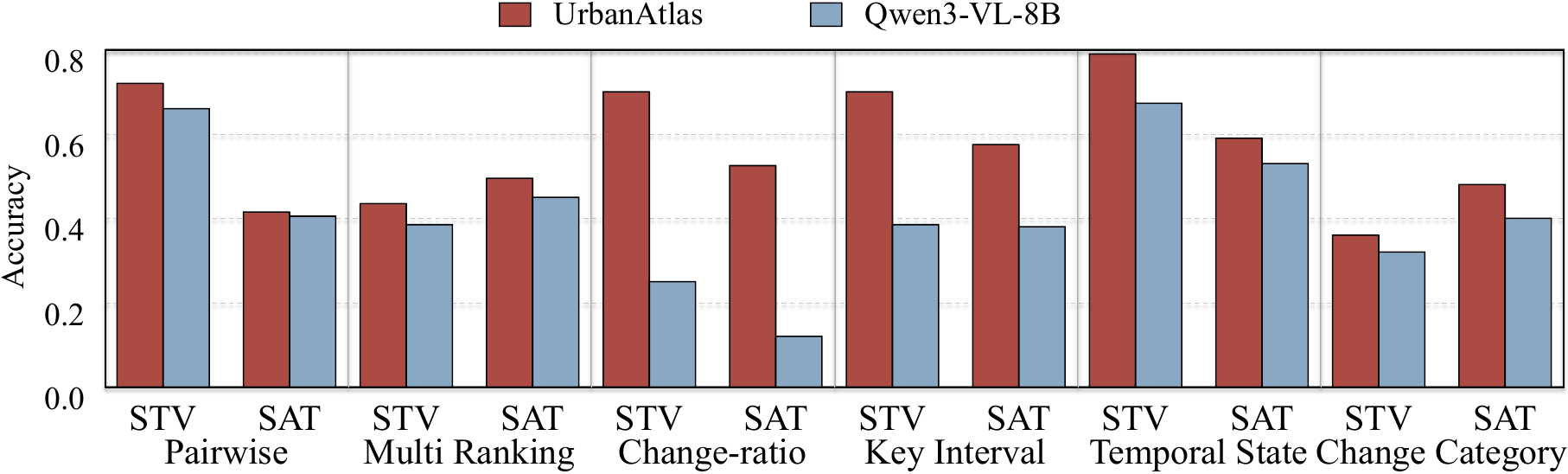}
    \caption{Per-task accuracy on unseen cities across street-view (STV) and satellite (SAT) imagery.}
    \label{fig:unseen_cities}
\end{figure}

\begin{figure}[htbp]
    \centering
    \begin{minipage}{0.6\linewidth}
        \centering
        \includegraphics[width=\linewidth]{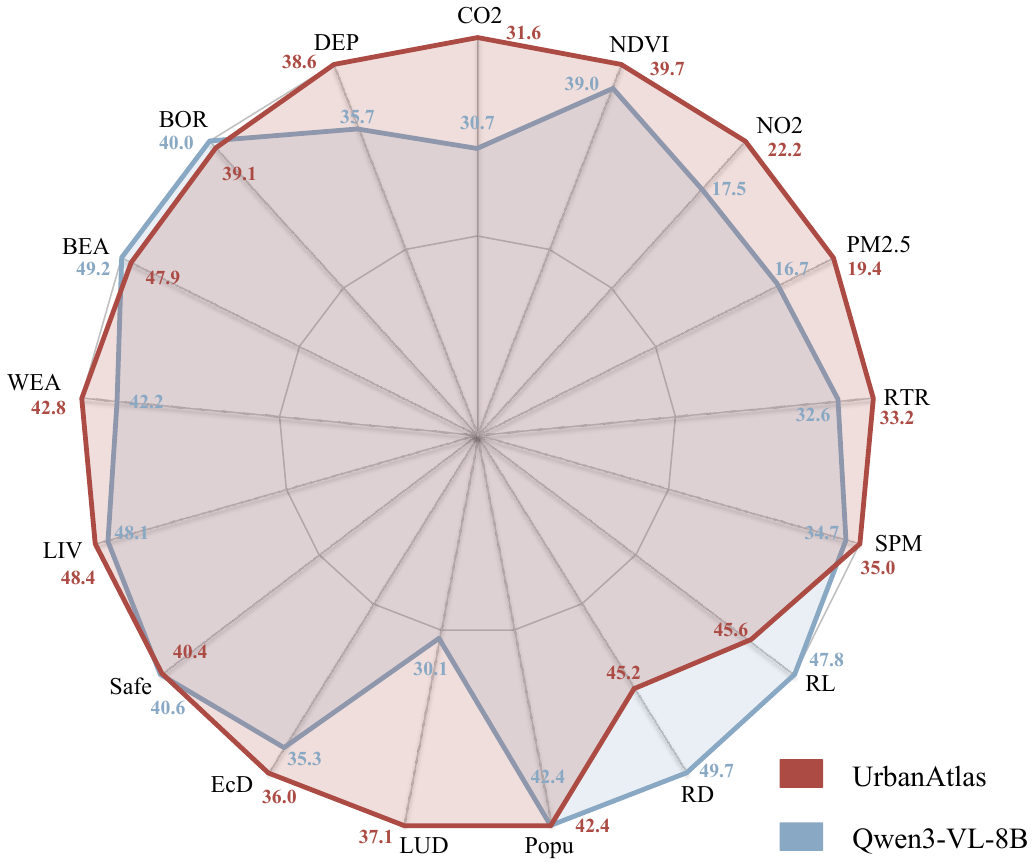}
    \end{minipage}\hfill
    \begin{minipage}{0.40\linewidth}
        \centering
        \includegraphics[width=\linewidth]{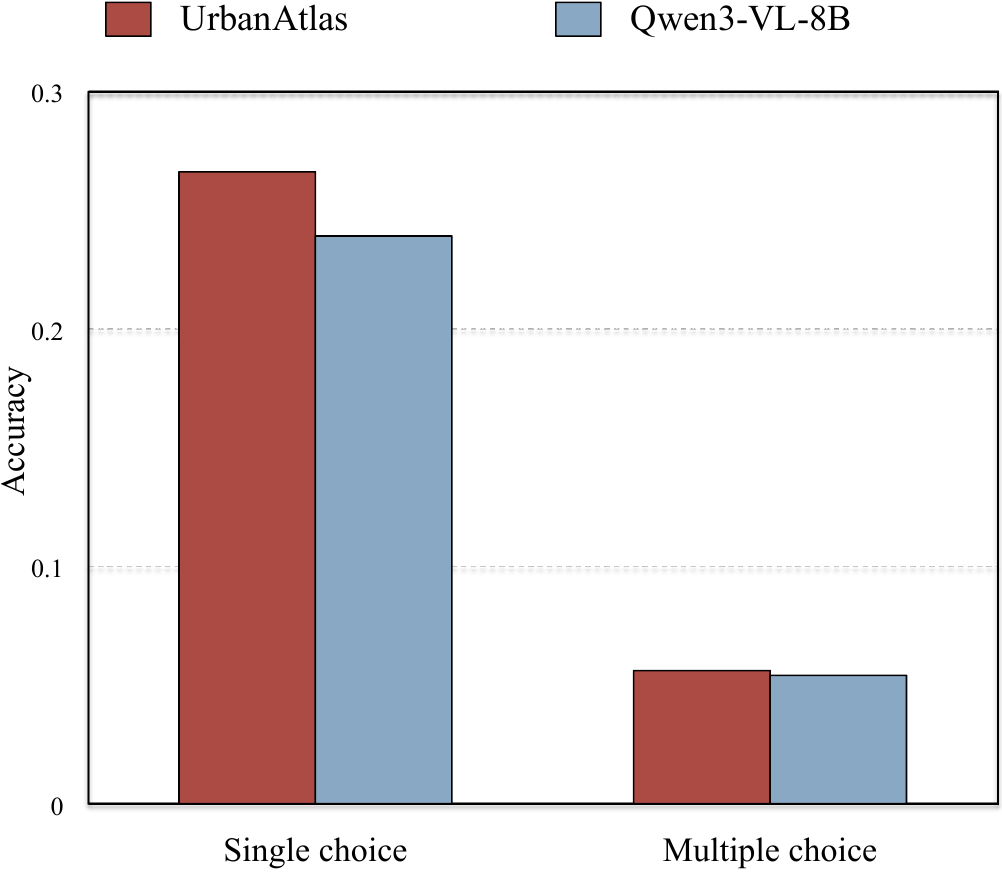}
    \end{minipage}
    \caption{Zero-shot transfer to external benchmarks. Left: per-indicator accuracy on temporal trend classification task of UrbanWell. Right: accuracy on DynamicVL CSE-QA.}
    \label{fig:external_benchmarks}
\end{figure}

\begin{figure}[htbp]
    \centering
    \includegraphics[width=0.99\linewidth]{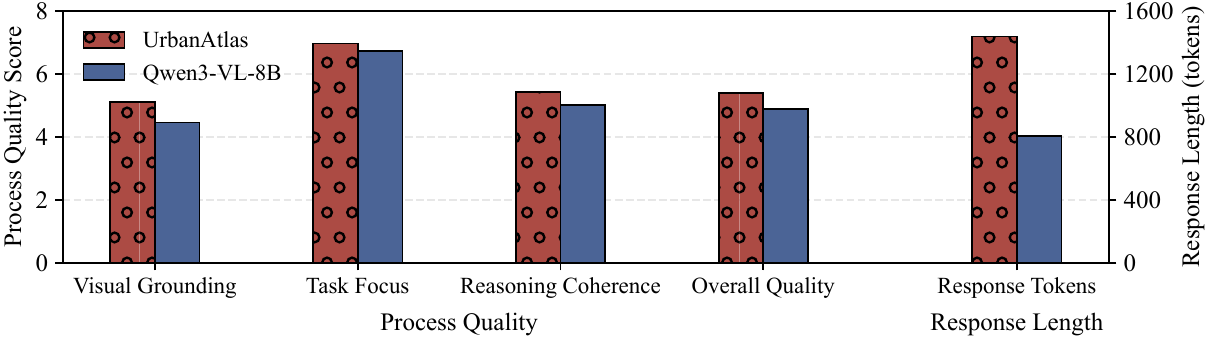}
    \caption{Process quality scores and average response length of UrbanAtlas and base model on the Change-ratio subset.}
    \label{fig:process_quality}
\end{figure}

\begin{figure*}[t]
    \centering
    \includegraphics[width=0.94\textwidth]{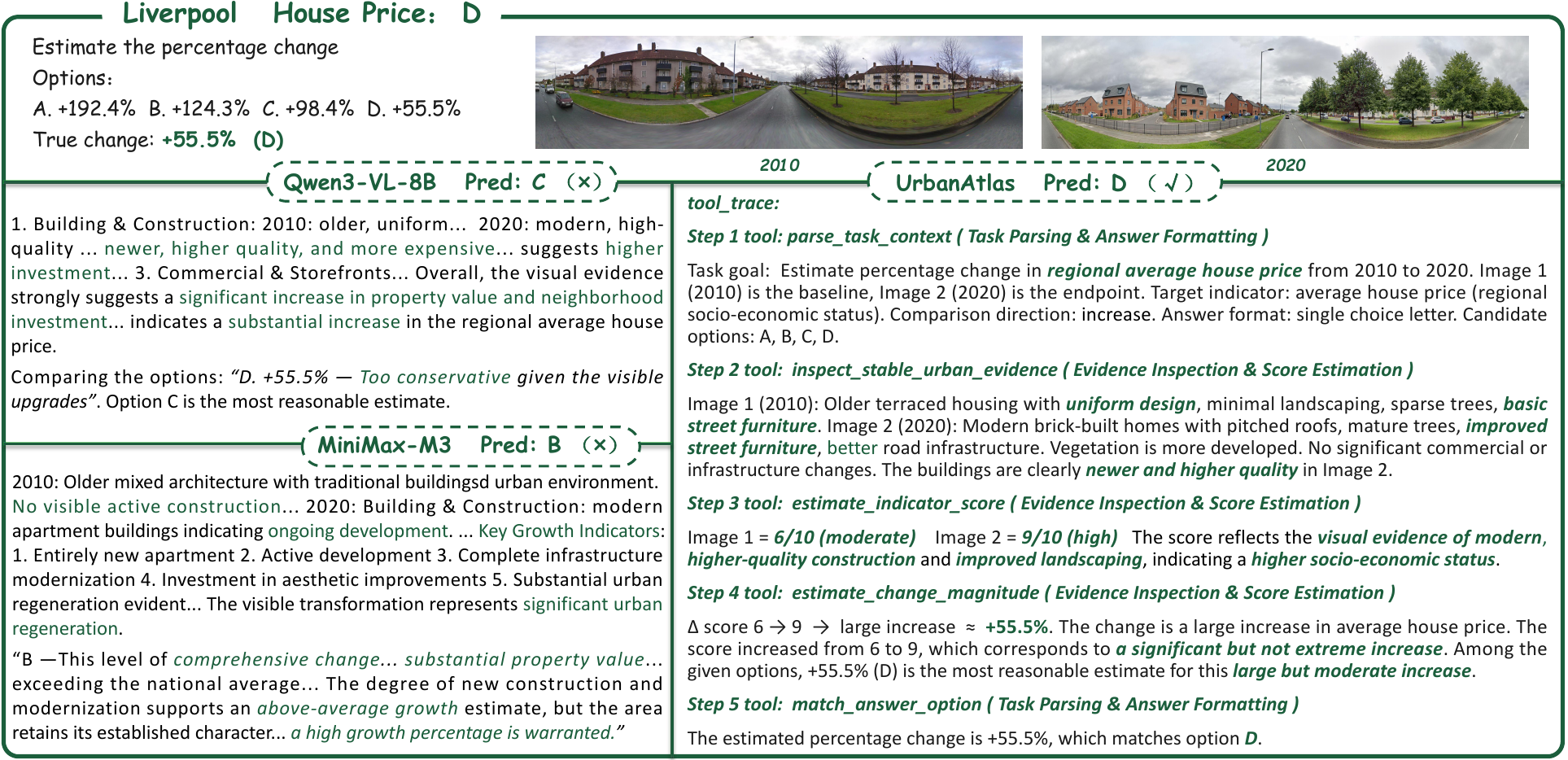}
    \caption{Qualitative comparison of reasoning patterns produced by different models. UrbanAtlas's virtual-tool trace grounds its estimate in explicit numeric scores, while baseline models reason without virtual tools and overestimate the change.}
    \label{fig:case_liverpool}
\end{figure*}

\subsection{Ablation Study}
\paragraph{Ablation of Reasoning and Training Design}
In Figure~\ref{fig:tool_reward_ablation}, we compare UrbanAtlas with variants removing virtual tools or the DPA reward, as well as different prompting configurations of the base model. ``w/o Training'' applies the same virtual-tool prompt as UrbanAtlas to the base model without further training, while ``Base+CoT'' uses conventional chain-of-thought prompting, with its configuration detailed in Appendix. Notably, ``w/o Training'' generally outperforms both ``Base+CoT'' and the original base model, demonstrating the effectiveness of agentic reasoning with virtual tools, which enables the model to autonomously select and execute relevant reasoning operations from a predefined tool pool. However, it remains weaker than the full UrbanAtlas in most settings, indicating that prompting alone cannot fully realize the benefits of this reasoning paradigm. Furthermore, removing either virtual tools or the DPA reward from the trained model degrades performance. These results highlight the complementary roles of virtual tools in structuring intermediate reasoning and process-aware supervision in optimizing these reasoning behaviors during training.

\paragraph{Ablation on Training Modalities}
We further investigate how street-view and satellite imagery contribute to the learned spatio-temporal reasoning capabilities by removing each modality from the training data. As shown in Figure~\ref{fig:sat_stv_ablation}, excluding either modality consistently degrades performance across both STV and SAT evaluation tasks, demonstrating that the two visual perspectives provide complementary supervision rather than supporting only their corresponding modality. On STV tasks, removing street-view data causes a particularly large drop in change-ratio estimation ($-0.125$), while removing satellite data also leads to consistent degradation across all three tasks. A similar cross-view effect is observed on SAT tasks, where removing satellite data reduces performance across all evaluated tasks, while removing street-view data causes the largest degradation on change-ratio estimation ($-0.170$). These results suggest that UrbanAtlas benefits from jointly learning ground-level and overhead observations, where the two modalities provide complementary visual evidence for learning transferable urban spatio-temporal patterns.
\subsection{Generalization of Reasoning Capabilities }
\paragraph{Generalization to Unseen Cities}
To test whether UrbanAtlas generalizes beyond the urban contexts seen during training rather than memorizing city-specific visual patterns, we hold out San Francisco, S\~{a}o Paulo, Nairobi, Leeds, and Paris, which span different continents and urban forms. None of these cities is included in training. Figure~\ref{fig:unseen_cities} summarizes performance on street-view and satellite imagery, with detailed results in Table~\ref{tab:combined} of the Appendix. For unseen cities setting, UrbanAtlas generalizes across both modalities, achieving its highest accuracy of $79.0\%$ on temporal-state verification. It also substantially improves change-ratio estimation, where the base model often performs at or below chance. On satellite imagery, accuracy increases from $12.0\%$ to $52.5\%$, exceeding the random baseline of $25\%$. Since these cities are entirely unseen during training, this advantage indicates transferable spatio-temporal reasoning rather than memorization of city-specific appearance.
\paragraph{Transfer to External Benchmarks}
To test generalization under genuinely different task formulations, we evaluate UrbanAtlas zero-shot on UrbanWell and DynamicVL. Figure~\ref{fig:external_benchmarks} summarizes the comparison with the base model, and Table~\ref{tab:urbanwell_dvl} in the Appendix provides detailed results. UrbanWell~\cite{xi2026urbanwell} casts temporal reasoning as classifying the change of an indicator between adjacent years into \emph{positive}, \emph{negative}, or \emph{no change}, with a random baseline of $33.3\%$. Across $17$ indicators spanning environmental, accessibility, urban-form, vitality, and perception categories, UrbanAtlas improves over the base model on $11$ of $17$ indicators, with the largest gains on land-use mix and NO\textsubscript{2}. From DynamicVL~\cite{xuan2025dynamicvl}, a benchmark for multi-temporal satellite understanding, we use its change-speed estimation (CSE) QA task, which probes building-area change dynamics across years. UrbanAtlas is at or above the base model on both single-choice ($26.6\%$ vs.\ $23.9\%$) and multiple-choice ($5.6\%$ vs.\ $5.4\%$) settings, corroborating that its learned reasoning transfers across benchmarks rather than being tied to our own evaluation format.

\subsection{Intermediate Reasoning Evaluation}
\paragraph{Reasoning Quality and Efficiency}
We evaluate the intermediate reasoning of UrbanAtlas and the base model on 100 aligned change-ratio cases, evenly split between satellite and street-view tasks. We use GPT-5.4-mini as the judge to assess each response along four dimensions: Visual Grounding, Task Focus, Reasoning Coherence, and Overall Quality. As shown in Figure~\ref{fig:process_quality}, UrbanAtlas consistently achieves higher scores across all four dimensions, with the largest improvement in visual grounding. It also produces longer responses, averaging approximately 1.4K tokens compared with 0.8K for the base model. These results indicate that UrbanAtlas develops more explicit, visually grounded, and coherent intermediate reasoning rather than merely improving final-answer accuracy.

\paragraph{Qualitative Case Study}
Figure~\ref{fig:case_liverpool} illustrates why virtual-tool reasoning improves accuracy on a representative case. Given a Liverpool street-view pair showing a neighborhood fully redeveloped from aging terraced housing into modern brick homes, two baselines -- Qwen3-VL-8B and MiniMax-M3 -- both correctly describe this transformation, yet overestimate its magnitude, converging on options B or C ($+124.3\%$/$+98.4\%$) instead of the ground truth D ($+55.5\%$); Qwen3-VL-8B even considers D explicitly before rejecting it as ``too conservative given the visible upgrades.'' Without an explicit numeric anchor, free-form reasoning maps a visually dramatic transformation directly onto a correspondingly extreme percentage. UrbanAtlas instead scores the two images independently on an absolute $1$-$10$ scale ($6\to9$) before computing the change, grounding the estimate in a fixed reference frame rather than a verbal impression of ``how big'' the change looks, and arrives at the correct, calibrated answer.

\section{Related Work}
\paragraph{Agentic Reasoning and Tool Use}
Agentic reasoning extends language models through multi-step reasoning and interaction. ReAct~\cite{yao2022react} interleaves reasoning with actions. Search-R1~\cite{jin2025search} learns multi-turn search interactions, ToolRL~\cite{qian2025toolrl} studies rewards for tool selection, and Tool-R1~\cite{zhang2025toolr1} supports compositional multi-step tool use. These approaches aid general reasoning but remain underexplored in urban sensing. CityRiSE~\cite{liu2025cityrise} encourages informative reasoning chains, while MMUEChange~\cite{xiao2026mmuechange} orchestrates specialized tools for change analysis. UrbanAtlas introduces virtual tools to structure task-specific intermediate reasoning for urban spatio-temporal sensing.
\paragraph{Urban Perception and Spatial Reasoning}
Urban benchmarks evaluate diverse capabilities~\cite{zhou2025urbench,xu2026citycube}. CityBench~\cite{feng2025citybench} evaluates urban tasks through a simulator-based platform, CityLens~\cite{liu2025citylens} assesses socioeconomic sensing from satellite and street-view imagery, and UrbanGeoEval~\cite{bao2026urbangeoeval} distinguishes urban knowledge from spatial logic. Other studies adapt foundation models to urban scenarios~\cite{zhang2025urbanmllm,yuan2024unist,sun2025cityvlm,wang2026cityvlm}. UrbanCLIP~\cite{yan2024urbanclip} and UrbanVLP~\cite{hao2025urbanvlp} learn urban visual representations for socioeconomic prediction by aligning imagery with textual descriptions at different granularities. CityGPT~\cite{feng2025citygpt} targets urban spatial cognition, while UrbanLLaVA~\cite{feng2025urbanllava} integrates street-view, satellite, geospatial, and trajectory information. These studies emphasize static perception, spatial knowledge, or single-time prediction. Our spatio-temporal sensing dataset and dynamic process-aware training framework jointly model multi-view urban perception, temporal change, and agentic reasoning.
\paragraph{Urban Dynamics Modeling and Temporal Reasoning}
Urban dynamics motivate temporal understanding. DynamicVL~\cite{xuan2025dynamicvl} studies long-term satellite imagery through change detection, regional quantification, and scene narratives. UrbanWell~\cite{xi2026urbanwell} evaluates spatio-temporal wellbeing reasoning across multiple urban indicators using satellite and street-view imagery, while UrbanFeel~\cite{he2026urbanfeel} assesses temporal change and subjective perception from street views. DVLChat~\cite{xuan2025dynamicvl} uses instruction tuning for change-oriented question answering, and Visual Chronicles~\cite{deng2025visualchronicles} discovers open-ended temporal trends in large image collections. ChangeChat~\cite{deng2024changechat} and Change-Agent~\cite{liu2024changeagent} generate bi-temporal change captions and analyses, while pixel-level methods~\cite{hafner2024continuousucd} detect satellite time-series changes. These studies emphasize change assessment, description, or detection. Our framework unifies multi-view urban perception, temporal evolution, and agentic reasoning.

\section{Conclusion}
In this paper, we introduce UrbanAtlas, an 8B agentic vision-language model for joint spatial, temporal, cross-view, and socioeconomic reasoning in urban sensing. Trained on a large-scale Spatio-Temporal Sensing Dataset, UrbanAtlas formulates diverse urban tasks as an agentic reasoning process, where the model autonomously selects and organizes virtual tools and performs the corresponding reasoning operations through its own visual interpretation, producing structured and evidence-grounded trajectories. A Dynamic Process-Aware reward further supervises tool use, intermediate reasoning, output structure, and answer accuracy through adaptive credit allocation. Extensive experiments demonstrate that UrbanAtlas outperforms strong baselines and generalizes well to unseen cities and external benchmarks.

\bibliographystyle{ACM-Reference-Format}
\bibliography{main}

\appendix
\section*{Appendix}
\section{Dataset Details}
\subsection{Dataset Composition}\label{sec:supp_dataset_composition}
\begin{figure}[htbp]
    \centering
    \includegraphics[width=1\linewidth]{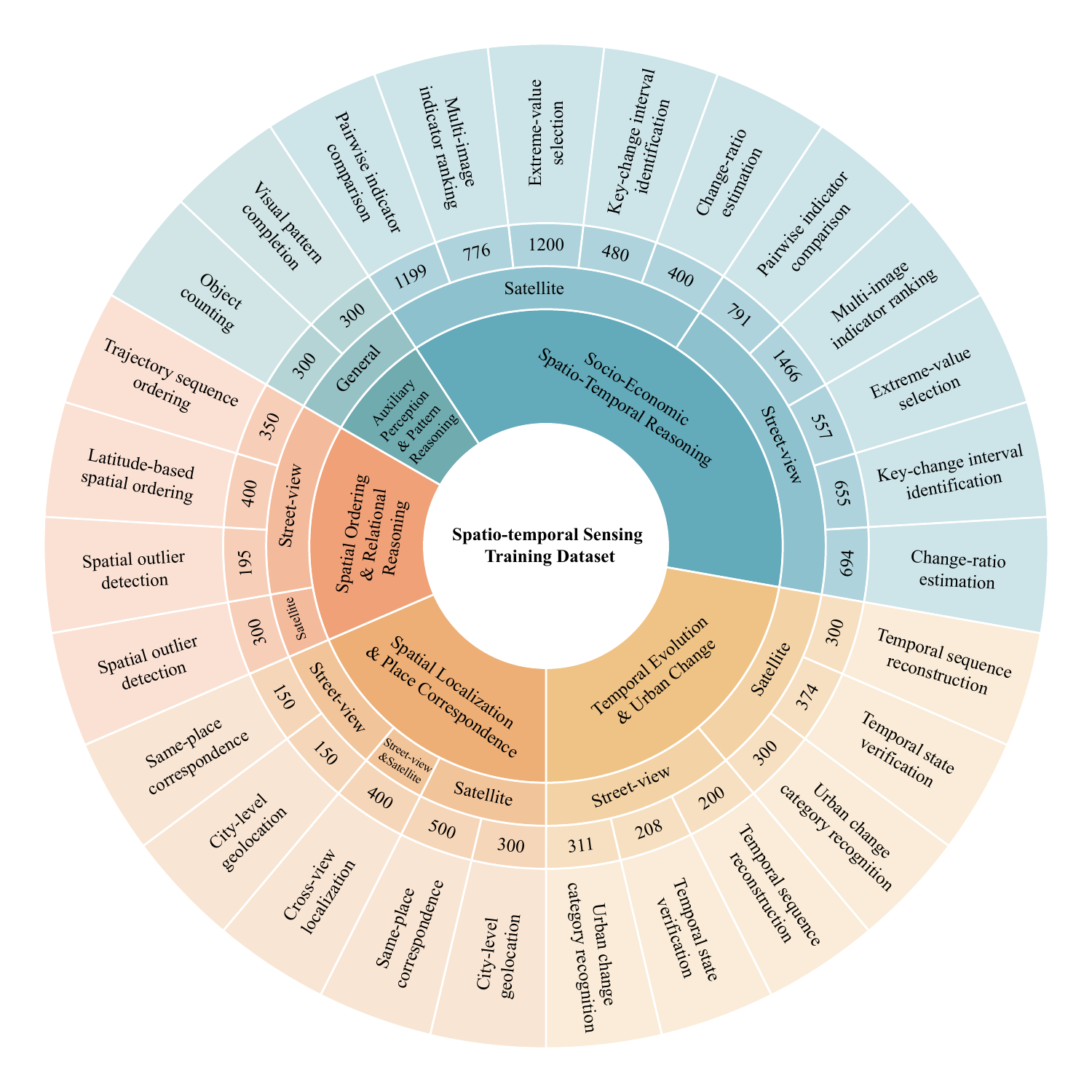}
    \caption{Composition of the Spatio-Temporal Sensing Training Dataset.}
    \label{fig:data_composition}

\end{figure}

Figure~\ref{fig:data_composition} summarizes the composition of our Spatio-Temporal Sensing Training Dataset across the five task families. Table~\ref{tab:training_data_statistics} reports the exact number of training data for every task and modality.
\subsection{Data Sources}
\paragraph{Imagery}
Each region in our Spatio-Temporal Sensing Dataset is represented by satellite and street-view imagery drawn from two sources. Satellite imagery is obtained from ArcGIS World Imagery (\url{arcgis.com}), which provides high-resolution aerial and satellite basemaps with multi-year historical coverage, allowing us to sample the same geographic tile at different points in time. Street-view imagery is obtained from Google Street View, using its historical-imagery feature to retrieve multiple exposures captured at the same location across different years, which underlies the temporal-change tasks in our dataset.

\paragraph{Indicators}
We construct four socio-economic and physical indicators, each mapped to the geographic footprint of its corresponding tile; Table~\ref{tab:datasource_sum} summarizes their sources and city coverage. For \textit{GDP}, we use a global gridded dataset providing GDP estimates at $1$km spatial resolution~\citep{wang2022gdp}, covering Cape Town, London, Moscow, New York, Paris, San Francisco, S\~{a}o Paulo, Sydney, and Tokyo. For \textit{Population}, we adopt estimates from WorldPop~\citep{tatem2017worldpop}, a global demographic dataset at the same $1$km resolution and over the same nine cities. For \textit{House Price}, we tailor the source to each country: for U.S.\ cities (Chicago, New York, San Francisco) we use the Zillow Home Value Index (ZHVI)~\citep{zillow2023housing} at the ZIP-code level; for U.K.\ cities (Birmingham, Leeds, Liverpool) we use Middle Layer Super Output Area (MSOA)-level house price estimates from the Healthy Cities dataset~\citep{han2023healthy}.
\begin{table*}[t]
\centering
\small
\setlength{\tabcolsep}{6pt}
\renewcommand\arraystretch{1.15}
\caption{Summary of the four indicators in UrbanAtlas and their data sources. \emph{BH-set} denotes the ten-city building-height coverage: Cape Town, London, Moscow, Nairobi, New York, Paris, San Francisco, S\~{a}o Paulo, Sydney, and Tokyo.}
\label{tab:datasource_sum}
\resizebox{\textwidth}{!}{%
\begin{tabular}{lll}
\toprule
\textbf{Indicator} & \textbf{Source} & \textbf{Coverage} \\
\midrule
GDP & Global gridded GDP, $1$km~\citep{wang2022gdp} & Cape Town, London, Moscow, New York, Paris, San Francisco, S\~{a}o Paulo, Sydney, Tokyo \\
Population & WorldPop, $1$km~\citep{tatem2017worldpop} & same $9$ cities as GDP \\
\multirow{2}{*}{House Price} & Zillow ZHVI, ZIP-code level~\citep{zillow2023housing} & Chicago, New York, San Francisco \\
 & Healthy Cities, MSOA level~\citep{han2023healthy} & Birmingham, Leeds, Liverpool \\
\multirow{7}{*}{Building Height}
 & WSF3D, 2012~\citep{esch2022wsf3d} & \multirow{2}{*}{BH-set ($10$ cities)} \\
 & GHS-BUILT-H R2023A, 2018~\citep{ghsbuilt2023} & \\
 & Open Buildings 2.5D Temporal, 2016--2023~\citep{sirko2023openbuildings} & Cape Town, Nairobi, S\~{a}o Paulo \\
 & IGN BD TOPO, 2021~\citep{ignbdtopo} & Paris \\
 & NYC Building Footprints, 2025~\citep{nycbuildingfootprints} & New York \\
 & USGS 3DEP lidar, DSM$-$DTM, 2022~\citep{usgs3depsf} & San Francisco \\
 & OpenStreetMap tags, stable tiles~\citep{openstreetmap} & BH-set ($10$ cities) \\
\bottomrule
\end{tabular}
}
\end{table*}

\begin{table*}[t]
\centering
\setlength{\tabcolsep}{3.2pt}
\small
\renewcommand\arraystretch{1.15}
 \caption{Combined generalization results (all values are accuracy \%). \emph{Unseen Cities}: $6$ task categories across street-view (STV) / satellite (SAT) imagery, entirely held-out cities. \emph{UrbanWell}: $17$ indicators grouped into $5$ domains, averaged within each domain. \emph{DVL}: DynamicVL CSE-QA. The best results are shown in bold.}
\label{tab:combined}
\resizebox{\textwidth}{!}{
\begin{tabular}{l cccccccccccc ccccc cc}
\toprule
& \multicolumn{12}{c}{Spatio-temporal Sensing Tasks (Unseen Cities)} & \multicolumn{5}{c}{UrbanWell} & \multicolumn{2}{c}{DVL} \\
\cmidrule(lr){2-13} \cmidrule(lr){14-18} \cmidrule(lr){19-20}
\multirow{2}{*}{Model}
& \multicolumn{2}{c}{Pairwise Comp.} & \multicolumn{2}{c}{Multi Ranking} & \multicolumn{2}{c}{Change-ratio}
& \multicolumn{2}{c}{Key Interval} & \multicolumn{2}{c}{Temporal State} & \multicolumn{2}{c}{Change Category}
& \multirow{2}{*}{Env.} & \multirow{2}{*}{Acc.} & \multirow{2}{*}{UrF.} & \multirow{2}{*}{Vit.} & \multirow{2}{*}{Per.}
& \multicolumn{2}{c}{CSE-QA} \\
\cmidrule(lr){2-3} \cmidrule(lr){4-5} \cmidrule(lr){6-7} \cmidrule(lr){8-9} \cmidrule(lr){10-11} \cmidrule(lr){12-13}
\cmidrule(lr){19-20}
& STV & SAT & STV & SAT & STV & SAT & STV & SAT & STV & SAT & STV & SAT
& & & & &
& Single & Multi \\
\midrule
Qwen3-VL-8B
& 66.0 & 40.5 & 38.5 & 45.0 & 25.0 & 12.0 & 38.5 & 38.0 & 67.3 & 53.0 & 32.0 & 40.0
& 26.0 & 33.7 & \textbf{48.8} & 35.9 & 42.6
& 23.9 & 5.4 \\
\textbf{UrbanAtlas}
& \textbf{72.0} & \textbf{41.5} & \textbf{43.5} & \textbf{49.5} & \textbf{70.0} & \textbf{52.5}
& \textbf{70.0} & \textbf{57.5} & \textbf{79.0} & \textbf{59.0} & \textbf{36.0} & \textbf{48.0}
& \textbf{28.2} & \textbf{34.1} & 45.4 & \textbf{38.5} & \textbf{42.9}
& \textbf{26.6} & \textbf{5.6} \\
\bottomrule
\end{tabular}}
\end{table*}

\begin{table*}[t]
\centering
\setlength{\tabcolsep}{3.5pt}
\small
\renewcommand\arraystretch{1.15}
\caption{Zero-shot transfer to external benchmarks. \emph{Left}: UrbanWell temporal trend classification ($3$-class, random $33.3\%$), accuracy (\%) over $17$ indicators; abbreviations: \emph{RTR}/\emph{SPM}=distance to restaurant/supermarket, \emph{RL}/\emph{RD}=road length/density, \emph{LUD}=land-use mix, \emph{EcD}=economic diversity, and \emph{LIV}/\emph{WEA}/\emph{BEA}/\emph{BOR}/\emph{DEP}=lively/wealthy/beautiful/boring/depressing. \emph{Right}: DynamicVL CSE-QA, accuracy (\%); \emph{CMP}=change-most-period identification, \emph{ME}=magnitude estimation, \emph{Agg.}=their aggregate, and \emph{BEC}=building-area-expansion cessation. Best result per column in \textbf{bold}.}

\label{tab:urbanwell_dvl}
\resizebox{\textwidth}{!}{
\begin{tabular}{l cccc cc cc ccc cccccc ccc c}
\toprule
& \multicolumn{17}{c}{UrbanWell} & \multicolumn{4}{c}{DVL} \\
\cmidrule(lr){2-18} \cmidrule(lr){19-22}
& \multicolumn{4}{c}{Environmental} & \multicolumn{2}{c}{Accessibility} & \multicolumn{2}{c}{Urban form}
& \multicolumn{3}{c}{Urban Vitality} & \multicolumn{6}{c}{Subjective Perception} & \multicolumn{3}{c}{Single choice} & Multi. \\
\cmidrule(lr){2-5} \cmidrule(lr){6-7} \cmidrule(lr){8-9} \cmidrule(lr){10-12} \cmidrule(lr){13-18} \cmidrule(lr){19-21} \cmidrule(lr){22-22}
\textbf{Model} & CO\textsubscript{2} & NDVI & NO\textsubscript{2} & PM\textsubscript{2.5} & RTR & SPM & RL & RD
& Popu & LUD & EcD & Safe & LIV & WEA & BEA & BOR & DEP
& CMP & ME & Agg. & BEC \\
\midrule
Qwen3-VL-8B & 30.7 & 39.0 & 17.5 & 16.7 & 32.6 & 34.7 & \textbf{47.8} & \textbf{49.7}
& 42.4 & 30.1 & 35.3 & \textbf{40.6} & 48.1 & 42.2 & \textbf{49.2} & \textbf{40.0} & 35.7
& 26.8 & 21.2 & 23.9 & 5.4 \\
\textbf{UrbanAtlas} & \textbf{31.6} & \textbf{39.7} & \textbf{22.2} & \textbf{19.4} & \textbf{33.2} & \textbf{35.0} & 45.6 & 45.2
& 42.4 & \textbf{37.1} & \textbf{36.0} & 40.4 & \textbf{48.4} & \textbf{42.8} & 47.9 & 39.1 & \textbf{38.6}
& \textbf{27.8} & \textbf{25.4} & \textbf{26.6} & \textbf{5.6} \\
\bottomrule
\end{tabular}}
\end{table*}

\begin{table*}[t]
\centering
\small
\caption{Detailed task-level statistics for the Spatio-Temporal Sensing Training Dataset.}
\label{tab:training_data_statistics}
\setlength{\tabcolsep}{5.5pt}
\renewcommand{\arraystretch}{1.08}

\begin{tabular}{llrrrrr}
\toprule
Task family & Task & SAT & STV & Cross-view & General & Total \\
\midrule
\multirow{5}{*}{Socio-Economic Spatio-Temporal Reasoning}
& Pairwise indicator comparison & 1,199 & 791 & -- & -- & 1,990 \\
& Multi-image indicator ranking & 776 & 1,466 & -- & -- & 2,242 \\
& Extreme-value selection & 1,200 & 557 & -- & -- & 1,757 \\
& Key-change interval identification & 480 & 655 & -- & -- & 1,135 \\
& Change-ratio estimation & 400 & 694 & -- & -- & 1,094 \\
\midrule
\multirow{3}{*}{Temporal Evolution \& Urban Change}
& Temporal sequence reconstruction & 300 & 200 & -- & -- & 500 \\
& Temporal state verification & 374 & 208 & -- & -- & 582 \\
& Urban change category recognition & 300 & 311 & -- & -- & 611 \\
\midrule
\multirow{3}{*}{Spatial Localization \& Place Correspondence}
& City-level geolocation & 300 & 150 & -- & -- & 450 \\
& Same-place correspondence & 500 & 150 & -- & -- & 650 \\
& Cross-view localization & -- & -- & 400 & -- & 400 \\
\midrule
\multirow{3}{*}{Spatial Ordering \& Relational Reasoning}
& Latitude-based spatial ordering & -- & 400 & -- & -- & 400 \\
& Trajectory sequence ordering & -- & 350 & -- & -- & 350 \\
& Spatial outlier detection & 300 & 195 & -- & -- & 495 \\
\midrule
\multirow{2}{*}{Auxiliary Perception \& Pattern Reasoning}
& Object counting & -- & -- & -- & 300 & 300 \\
& Visual pattern completion & -- & -- & -- & 300 & 300 \\
\midrule
\multicolumn{2}{l}{\textbf{Total}} & \textbf{6,129} & \textbf{6,127}
& \textbf{400} & \textbf{600} & \textbf{13,256} \\
\bottomrule
\end{tabular}
\end{table*}

\begin{table*}[t]
\centering
\caption{Prompt-parity evaluation in seen cities. Original denotes the baseline prompt without the virtual-tool template; Tool denotes the added virtual-tool template. All values are accuracy. The best result in each column is shown in \textbf{bold}, and the second-best is underlined. Micro pools all evaluated questions, while Macro is the unweighted mean over the twelve settings.}
\label{tab:prompt_parity}
\resizebox{\textwidth}{!}{
\begin{tabular}{ll cccccccccccc cc}
\toprule
\multirow{2}{*}{Model} & \multirow{2}{*}{Prompt}
& \multicolumn{2}{c}{Pairwise Comp.} & \multicolumn{2}{c}{Multi Ranking}
& \multicolumn{2}{c}{Change-ratio} & \multicolumn{2}{c}{Key Interval}
& \multicolumn{2}{c}{Temporal State} & \multicolumn{2}{c}{Change Category}
& \multirow{2}{*}{Micro} & \multirow{2}{*}{Macro} \\
\cmidrule(lr){3-4}\cmidrule(lr){5-6}\cmidrule(lr){7-8}\cmidrule(lr){9-10}\cmidrule(lr){11-12}\cmidrule(lr){13-14}
& & STV & SAT & STV & SAT & STV & SAT & STV & SAT & STV & SAT & STV & SAT & & \\
\midrule
GPT-5.4-mini & Original & 0.700 & 0.500 & \underline{0.420} & \textbf{0.530} & \underline{0.690} & \textbf{0.710} & 0.485 & 0.420 & \underline{0.630} & 0.500 & \textbf{0.760} & 0.380 & \underline{0.558} & \underline{0.560} \\
             & Tool & 0.605 & 0.500 & 0.395 & 0.375 & 0.655 & 0.570 & \textbf{0.525} & \underline{0.475} & 0.470 & \textbf{0.620} & \underline{0.700} & 0.420 & 0.518 & 0.526 \\
\midrule
Qwen3.5-27B & Original & \underline{0.705} & 0.440 & 0.415 & 0.520 & 0.560 & 0.560 & 0.435 & 0.290 & 0.370 & 0.260 & 0.540 & 0.360 & 0.470 & 0.455 \\
             & Tool & 0.700 & \underline{0.525} & 0.380 & \underline{0.525} & 0.585 & \underline{0.685} & \underline{0.515} & 0.330 & 0.270 & 0.410 & 0.680 & \underline{0.440} & 0.512 & 0.504 \\
\midrule
\textbf{UrbanAtlas} & Tool & \textbf{0.725} & \textbf{0.740} & \textbf{0.440} & 0.470 & \textbf{0.740} & \underline{0.685} & 0.490 & \textbf{0.540} & \textbf{0.680} & \underline{0.600} & 0.640 & \textbf{0.580} & \textbf{0.608} & \textbf{0.611} \\
\bottomrule
\end{tabular}}
\end{table*}

\begin{table*}[!t]
    \centering
\caption{Statistical robustness across repeated inference runs. Each cell reports the mean accuracy gain of UrbanAtlas over Qwen3-VL-8B in percentage points, followed by its 95\% paired-bootstrap confidence interval and the two-sided paired-permutation $p$-value.}
    \label{tab:statistical_robustness}
    \resizebox{\textwidth}{!}{
    \begin{tabular}{lcccccc}
    \toprule
    \multirow{2}{*}{}
    & \multicolumn{2}{c}{Pairwise Comp.}
    & \multicolumn{2}{c}{Multi Ranking}
    & \multicolumn{2}{c}{Change-ratio} \\
    \cmidrule(lr){2-3}\cmidrule(lr){4-5}\cmidrule(lr){6-7}
    & STV & SAT & STV & SAT & STV & SAT \\
    \midrule
    Seen
    & $+5.88\,[1.12,10.88];\ 0.024$
    & $+8.63\,[3.38,14.00];\ 0.001$
    & $+8.25\,[3.88,12.75];\ 0.001$
    & $+6.25\,[1.87,10.88];\ 0.009$
    & $+39.12\,[32.38,45.63];\ 0.0001$
    & $+48.00\,[41.50,54.38];\ 0.0001$ \\
    \midrule
    Unseen
    & $+4.88\,[0.50,9.38];\ 0.042$
    & $+3.37\,[-2.75,9.50];\ 0.322$
    & $+5.13\,[0.75,9.62];\ 0.031$
    & $+4.63\,[0.50,8.88];\ 0.039$
    & $+40.00\,[34.12,46.00];\ 0.0001$
    & $+38.50\,[32.00,45.00];\ 0.0001$ \\
    \bottomrule
    \end{tabular}}
    
    \vspace{3pt}
    
    \resizebox{\textwidth}{!}{
    \begin{tabular}{lcccccc}
    \toprule
    \multirow{2}{*}{}
    & \multicolumn{2}{c}{Key Interval}
    & \multicolumn{2}{c}{Temporal State}
    & \multicolumn{2}{c}{Change Category} \\
    \cmidrule(lr){2-3}\cmidrule(lr){4-5}\cmidrule(lr){6-7}
    & STV & SAT & STV & SAT & STV & SAT \\
    \midrule
    Seen
    & $+6.12\,[0.25,12.00];\ 0.045$
    & $+8.25\,[1.00,15.38];\ 0.042$
    & $+13.40\,[2.00,24.96];\ 0.027$
    & $+12.50\,[5.00,19.75];\ 0.001$
    & $+12.75\,[1.50,24.00];\ 0.041$
    & $+13.00\,[4.00,22.00];\ 0.009$ \\
    \midrule
    Unseen
    & $+12.38\,[7.25,17.50];\ 0.0001$
    & $+20.88\,[13.75,28.00];\ 0.0001$
    & $+19.00\,[10.42,27.42];\ 0.0001$
    & $+7.75\,[0.50,14.75];\ 0.048$
    & $+15.00\,[4.00,26.50];\ 0.016$
    & $+8.50\,[-0.50,18.00];\ 0.098$ \\
    \bottomrule
    \end{tabular}}
    \end{table*}

For \textit{Building Height}, we combine several complementary sources, since no single dataset offers consistent global coverage at adequate resolution and recency. As a global baseline available for every city in our building-height set (Cape Town, London, Moscow, Nairobi, New York, Paris, San Francisco, S\~{a}o Paulo, Sydney, and Tokyo), we extract two temporal epochs from global raster products: an earlier ($\sim$2012) estimate from the World Settlement Footprint 3D dataset~\citep{esch2022wsf3d}, which derives building height from TanDEM-X/TerraSAR-X radar interferometry, and a 2018 estimate from GHS-BUILT-H R2023A~\citep{ghsbuilt2023}, released by the European Commission's Joint Research Centre. For Cape Town, Nairobi, and S\~{a}o Paulo, where these global rasters are comparatively coarse, we supplement them with Google's Open Buildings 2.5D Temporal Dataset~\citep{sirko2023openbuildings}, which provides higher-resolution per-building height and presence estimates for 2016--2023. For three cities with high-quality official building-level records, we substitute or supplement with local government data: Paris uses the height field from IGN's BD TOPO topographic database~\citep{ignbdtopo}; New York uses the roof-height field of the NYC Building Footprints dataset~\citep{nycbuildingfootprints}, maintained by the city's Department of Information Technology and Telecommunications; and San Francisco uses a building-height raster we derive by differencing the digital surface and terrain models from USGS 3D Elevation Program airborne lidar collected over the Bay Area~\citep{usgs3depsf}. Since these sources differ in sensing modality and are not directly comparable in scale, we calibrate them against a common reference derived from OpenStreetMap~\citep{openstreetmap} building-height tags: for each city, we identify tiles whose OSM-tagged building height has remained unchanged over the past two decades, and use the ratio between each dataset's estimate and the OSM-derived estimate on this stable subset to rescale that dataset's outputs before merging.

\subsection{Dataset Construction}
\label{sec:dataset_construction}

\paragraph{Spatial Label Alignment}
We align socioeconomic labels with the geographic footprints of the images.
For satellite imagery, zoom-15 tiles serve as the common spatial reference:
GDP and population are aggregated from the corresponding raster windows.
For U.S. house prices, ZIP-code-level Zillow records are first mapped to
Census Tracts through a ZCTA-to-tract crosswalk and averaged within each
tract, after which the tract-level values are assigned to the corresponding
zoom-15 tiles. U.K. house-price records are mapped from MSOAs to the
corresponding tiles. Building-height labels summarize valid height
estimates within each tile. Street-view images are linked to the corresponding
socioeconomic regions using their geographic coordinates.
\paragraph{Temporal Matching}
Since the indicator sources have different observation schedules, each image
is matched to the nearest available observation year for the corresponding
indicator. The matched indicator year is recorded in the indicator--image
tables, with an absolute difference of at most one year from the image year.
\paragraph{Noise Filtering and Quality Control}
During preprocessing, we remove records with missing or invalid indicator
values and exclude invalid building-height estimates. During temporal-change
task construction, we filter out samples with non-positive denominators,
implausible change ratios, or changes below the minimum useful threshold.
\paragraph{Cross-city Normalization}
House-price records from Zillow in the United States and Healthy Cities in
the United Kingdom are converted to common units before merging. For building
height, we use stable tiles with OSM building-height records as a common
reference. For each source and observation year, we compute the mean ratio
of source height estimates to OSM reference heights across these tiles.
The corresponding height estimates are then divided by this calibration
factor before being merged into the final indicator table.
\section{Additional Experiments}
\subsection{Extended Analysis of Main Results}
\label{sec:extended_main_results}

\paragraph{Prompt-parity Evaluation}
The baselines in Table~\ref{tab:overall_performance} were evaluated without
our virtual-tool template, which is a component of the proposed method.
The \textit{w/o Training} ablation demonstrates the benefit of this template
on Qwen3-VL-8B, while remaining below the trained UrbanAtlas,
indicating that prompting alone does not fully account for the model's gains.
To further assess performance under prompt parity, we evaluate GPT-5.4-mini
and Qwen3.5-27B with the same virtual-tool template.
Table~\ref{tab:prompt_parity} reports the results across six tasks and two
imagery modalities in seen cities. Adding the virtual-tool template changes
the micro-average accuracy from 0.558 to 0.518 for GPT-5.4-mini and from 0.470
to 0.512 for Qwen3.5-27B. Thus, the template does not uniformly
improve all baselines and both remain below UrbanAtlas's
micro-average and macro-average accuracies of 0.608 and 0.611 respectively even when given the template.
\paragraph{Statistical Robustness over Multiple Runs}
To assess the stability of the reported gains, we conduct three
additional inference runs for UrbanAtlas and Qwen3-VL-8B and combine
them with the original evaluation, yielding four runs per model. We report
the mean accuracy gain across runs, together with its 95\% confidence interval
from 10,000 paired bootstrap resamples and a two-sided $p$-value from 10,000
paired permutation tests. Both procedures
operate at the question level and keep repeated predictions for the same
question together. UrbanAtlas achieves higher mean accuracy in all 24
task--modality--split settings, with statistically significant improvements
in 22 settings at the unadjusted $p<0.05$ level. Table~\ref{tab:statistical_robustness}
summarizes the paired accuracy gains, confidence intervals, and significance
tests for all settings.
\begin{table*}[!t]
    \centering
    \setlength{\tabcolsep}{3.2pt}
    \scriptsize
    \renewcommand\arraystretch{1.15}
    \caption{Option-free evaluation on seen and unseen cities. We report MAE and $R^2$ for numerical prediction, Spearman's $\rho$ and Kendall's $\tau$ for complete ranking, and accuracy for category recognition. Lower MAE is better; higher $R^2$, $\rho$, $\tau$, and accuracy are better. Best result in \textbf{bold}.}
    \label{tab:option_free}
    
    \resizebox{1\textwidth}{!}{
    \begin{tabular}{ll*{18}{c}}
    \toprule
    \multirow{2}{*}{} & \multirow{2}{*}{Model}
& \multicolumn{4}{c}{Pairwise Comp. (MAE $\downarrow$ $R^2$ $\uparrow$)}
& \multicolumn{4}{c}{Multi Ranking ($\rho$ $\uparrow$ $\tau$ $\uparrow$)}
& \multicolumn{4}{c}{Change-ratio (MAE $\downarrow$ $R^2$ $\uparrow$)}
& \multicolumn{4}{c}{Key Interval (MAE $\downarrow$ $R^2$ $\uparrow$)}
& \multicolumn{2}{c}{Change Category (Acc. $\uparrow$)} \\
\cmidrule(lr){3-6}\cmidrule(lr){7-10}\cmidrule(lr){11-14}\cmidrule(lr){15-18}\cmidrule(lr){19-20}
& & STV & SAT & STV & SAT & STV & SAT & STV & SAT & STV & SAT & STV & SAT & STV & SAT & STV & SAT & STV & SAT \\
    \midrule
    \multirow{2}{*}{Seen}
    & Qwen3-VL-8B & 1.159 & 1.628 & 0.240 & -20.214 & 0.570 & 0.525 & 0.513 & 0.461 & 1.706 & 2.758 & -0.631 & -2.320 & 1.353 & 2.033 & -0.304 & -17.267 & 0.725 & 0.500 \\
    & \textbf{UrbanAtlas} & \textbf{1.099} & \textbf{1.024} & \textbf{0.275} & \textbf{-0.108} & \textbf{0.660} & \textbf{0.570} & \textbf{0.587} & \textbf{0.507} & \textbf{1.646} & \textbf{1.931} & \textbf{-0.518} & \textbf{-0.580} & \textbf{1.129} & \textbf{1.400} & \textbf{0.422} & \textbf{-0.043} & \textbf{0.750} & \textbf{0.625} \\
    \midrule
    \multirow{2}{*}{Unseen}
    & Qwen3-VL-8B & 1.244 & 1.472 & -1.407 & -4.115 & 0.625 & 0.603 & 0.547 & 0.553 & 1.862 & 2.305 & -0.883 & -1.815 & 1.561 & 1.342 & -0.283 & -0.671 & 0.425 & 0.450 \\
    & \textbf{UrbanAtlas} & \textbf{0.792} & \textbf{0.879} & \textbf{0.019} & \textbf{-0.280} & \textbf{0.650} & \textbf{0.650} & \textbf{0.573} & \textbf{0.587} & \textbf{1.500} & \textbf{2.037} & \textbf{-0.281} & \textbf{-0.792} & \textbf{1.422} & \textbf{1.248} & \textbf{-0.0003} & \textbf{-0.464} & \textbf{0.675} & \textbf{0.575} \\
    \bottomrule
    \end{tabular}}
    \end{table*}

\begin{table*}[t]
\centering
\setlength{\tabcolsep}{8pt}
\footnotesize
\renewcommand\arraystretch{1.15}
\caption{Ablation of dynamic credit allocation. Fixed initial and Dynamic use
the same reward components and process supervision; they differ only in whether
the component and step weights are updated during training. Best result in \textbf{bold}.}
\label{tab:dynamic_credit_ablation}
\begin{tabular}{lcccccc}
\toprule
\multirow{2}{*}{Model/weights}
& \multicolumn{2}{c}{Pairwise Comp.}
& \multicolumn{2}{c}{Change-ratio}
& \multicolumn{2}{c}{Key Interval} \\
\cmidrule(lr){2-3}\cmidrule(lr){4-5}\cmidrule(lr){6-7}
& STV & SAT & STV & SAT & STV & SAT \\
\midrule
Qwen3-VL-8B & 0.665 & 0.610 & 0.350 & 0.165 & 0.445 & 0.480 \\
Fixed initial & 0.720 & 0.645 & 0.695 & 0.590 & 0.465 & 0.505 \\
Dynamic & \textbf{0.725} & \textbf{0.740} & \textbf{0.740} & \textbf{0.685} & \textbf{0.490} & \textbf{0.540} \\
\bottomrule
\end{tabular}
\end{table*}

\paragraph{Option-free Evaluation}
To evaluate whether UrbanAtlas's gains transfer beyond candidate-option
selection, we reformulate five tasks with option-free outputs:
\textit{pairwise indicator comparison} is decomposed into single-image
questions requiring absolute indicator values; \textit{multi-image indicator
ranking} requires a complete image ordering without candidate permutations;
\textit{change-ratio estimation} requires direct percentage predictions;
\textit{key-change interval identification} is decomposed into two
adjacent-interval questions that each require a percentage change;
and \textit{urban change category recognition} requires category names rather
than option letters. For each modality and city split, the evaluation contains 200 pairwise-comparison predictions, 100 multi-image rankings, 200 change-ratio predictions, 400 key-interval predictions, and 40 change-category predictions. Numerical predictions are evaluated using MAE and $R^2$ after indicator-wise normalization to a 1--10 reference scale
within each evaluation setting. Rankings are evaluated using Spearman's $\rho$ and Kendall's $\tau$, while category predictions
are evaluated using accuracy. We compare UrbanAtlas with Qwen3-VL-8B
separately across satellite and street-view imagery in seen and unseen cities.
Table~\ref{tab:option_free} reports all these metrics for each task. UrbanAtlas outperforms Qwen3-VL-8B across all settings, demonstrating that its gains extend beyond
multiple-choice option selection to direct numerical, ranking, and categorical
prediction.
\subsection{Ablation of Dynamic Credit Allocation}
\label{sec:dynamic_credit_allocation}

\paragraph{Reproducible Credit Allocation}
For the structure, tool-policy, process, and accuracy components, the prior
weights are $\boldsymbol{\pi}=(0.05,0.10,0.15,0.70)$, with signal floor
$\gamma=0.02$ and standard-deviation floor $\epsilon=0.02$, keeping accuracy
dominant. \linebreak$\mathrm{NormalizeAndConstrain}$ first normalizes the component weights
to sum to one, clips the first three weights to $[0.02,0.10]$,
$[0.03,0.15]$, and $[0.05,0.25]$, respectively, and clamps the accuracy weight
to $[0.55,0.85]$. It then proportionally rescales the other components to sum
to $1-w_{\mathrm{acc}}$. Step weights are obtained by normalizing
$S_k+0.02$ within each task, and all weights are represented to six decimal
places. Calibration is performed once before training and subsequently once
per epoch, where each epoch corresponds to a complete pass over the training
set. The calibrated weights remain fixed throughout the epoch. Each calibration uses 500 prompts with five
rollouts per prompt, up to 2,500 rollouts per update, with temperature $0.6$ and
$\mathrm{top\_p}=0.95$.
\paragraph{Dynamic Allocation Ablation}
To isolate the contribution of dynamic credit allocation, we compare fixed and
dynamic weights under identical reward components and process supervision.
The fixed-weight variant freezes the component and step weights at their pre-training,
first-round base-model values. Table~\ref{tab:dynamic_credit_ablation} compares
this fixed initial variant with dynamic allocation. Dynamic allocation
outperforms fixed weights across both modalities on the three selected tasks, supporting its
added benefit when the reward components and process supervision are held
constant.
\label{sec:controlled_reasoning_comparisons}
\subsection{Controlled Comparisons of Reasoning Strategies}
\label{sec:controlled_reasoning_comparisons}
\paragraph{CoT and Virtual-tool Prompting}
To complement the prompting comparisons in
Figure~\ref{fig:tool_reward_ablation}, we provide the Base+CoT configuration
and additional base-model results. Base+CoT uses Qwen3-VL-8B with a prescribed
\textit{understand, inspect, reason, and check} workflow, retaining the original
questions, images, and options. In contrast, the virtual-tool catalog specifies
reasoning operations from which the model selects and orders a trajectory,
rather than prescribing a fixed workflow. CoT and virtual-tool inference use
temperature $0$ and a 10,000-token response cap; their realized response lengths
are not matched. Table~\ref{tab:base_reasoning_comparison} compares Base,
Base+CoT, and Base+virtual tools, the latter corresponding to
\textit{w/o Training}. Base+virtual tools outperforms both alternatives across
the four reported task--modality settings, providing complementary evidence
for the benefit of virtual-tool prompting at the base-model level.
\begin{table}[t]
\centering
\footnotesize
\setlength{\tabcolsep}{3.2pt}
\renewcommand\arraystretch{1.15}
\caption{Base-model prompting comparisons. All settings use Qwen3-VL-8B. Best result in \textbf{bold}.}
\label{tab:base_reasoning_comparison}
\begin{tabular}{lcccc}
\toprule
\multirow{2}{*}{Setting} & \multicolumn{2}{c}{Multi Ranking} & \multicolumn{2}{c}{Change-ratio} \\
\cmidrule(lr){2-3}\cmidrule(lr){4-5}
& STV & SAT & STV & SAT \\
\midrule
Base & 0.395 & 0.400 & 0.350 & 0.165 \\
Base+CoT & 0.365 & 0.400 & 0.395 & 0.170 \\
Base+virtual tools & \textbf{0.425} & \textbf{0.405} & \textbf{0.410} & \textbf{0.200} \\
\bottomrule
\end{tabular}
\end{table}

\begin{table}[t]
\centering
\footnotesize
\setlength{\tabcolsep}{3.2pt}
\renewcommand\arraystretch{1.15}
\caption{Comparison of three tool execution settings using the same UrbanAtlas model without retraining on three selected street-view tasks in seen cities. UA denotes UrbanAtlas. Best result in \textbf{bold}.}
\label{tab:external_tool_execution}
\begin{tabular}{lccc}
\toprule
Execution setting & Multi Ranking & Change-ratio & Key Interval \\
\midrule
UA/virtual & \textbf{0.440} & \textbf{0.740} & 0.490 \\
UA/HTTP & 0.430 & 0.640 & 0.470 \\
UA/model-tool & \textbf{0.440} & 0.690 & \textbf{0.500} \\
\bottomrule
\end{tabular}
\end{table}

\paragraph{External Tool Execution}
To examine transfer to conventional tool use, we evaluate the same UrbanAtlas
model without retraining under two alternative execution settings. In the HTTP
setting, external tools return context, ADE20K statistics, and their changes.
In the model-tool setting, a separate UrbanAtlas executor performs the original
tool operations. JSON calls and results allow the controller to select tools,
receive outputs, and continue reasoning. These multi-round evaluations use
separate total budgets. Table~\ref{tab:external_tool_execution} reports accuracy
on three selected street-view tasks in seen cities. Virtual execution achieves the highest
change-ratio accuracy, while the model-tool setting matches its ranking
accuracy and achieves the highest key-interval accuracy. These results
show that UrbanAtlas can operate with external tools or a separate
model executor without retraining.

\begin{figure*}[t]
    \centering
    \includegraphics[width=0.99\textwidth]{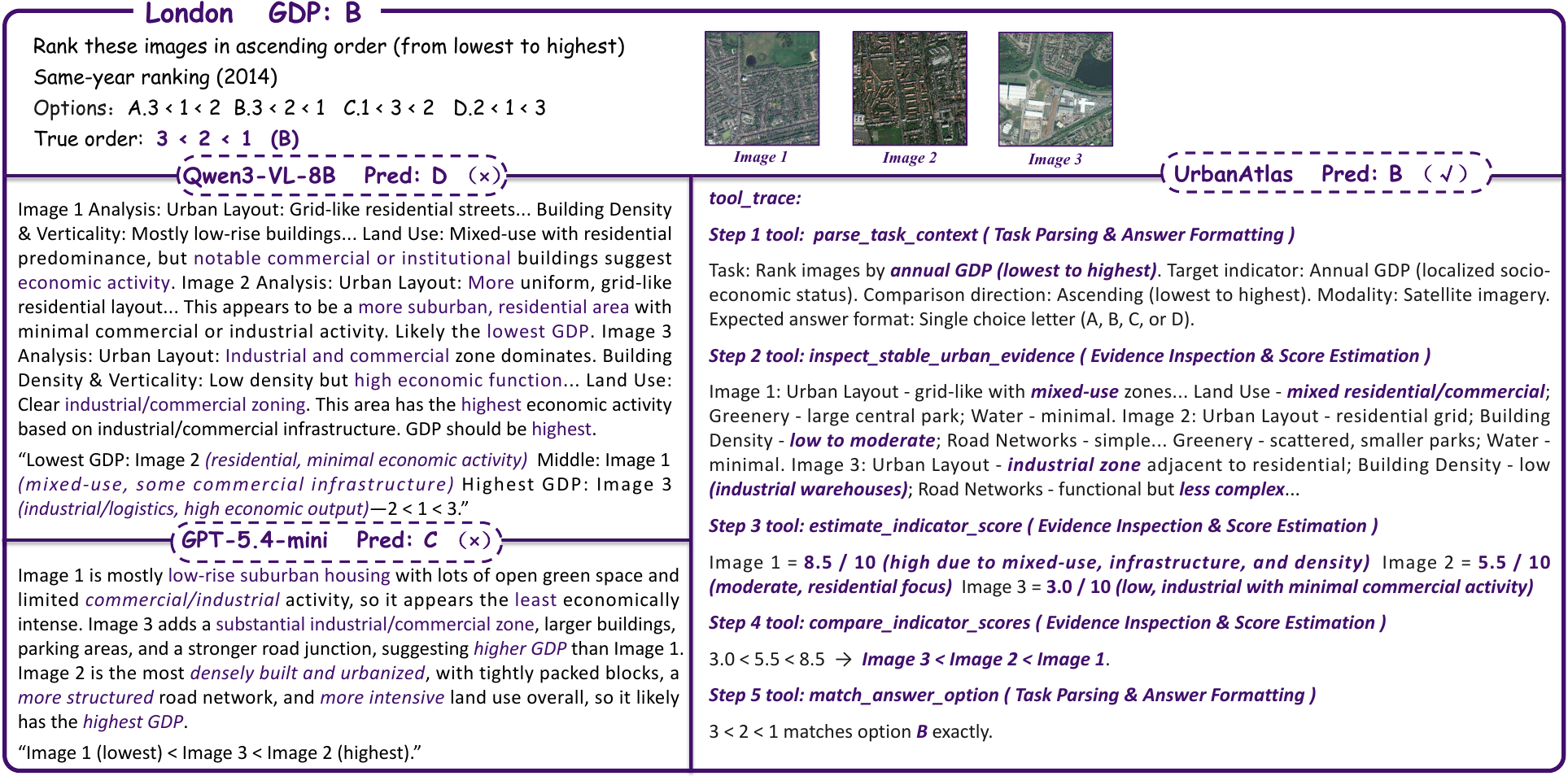}
    \caption{Additional qualitative case on the satellite ranking task. UrbanAtlas's virtual-tool trace scores each location independently before ranking, while baseline models anchor on a single salient feature and misjudge its economic sign.}
    \label{fig:case_london}
\end{figure*}
\begin{table*}[t]
\centering
\small
\setlength{\tabcolsep}{6.5pt}
\renewcommand{\arraystretch}{1.08}
\caption{The hyperparameter settings of UrbanAtlas.}
\label{tab:training_hyperparameters}
\begin{tabular}{lclc}
\toprule
Hyperparameter & Value & Hyperparameter & Value \\
\midrule
Global batch size & 256 &  Training strategy & Full-parameter FSDP\\
Rollout batch size & 1,024 &  Min pixel & 50,176\\
Learning rate & $1\times10^{-6}$ & Max pixel & 100,352 \\
Weight decay & $1\times10^{-2}$ &  Training precision & BF16\\
Optimizer strategy & AdamW & KL coefficient & 0.01\\
Rollout $N$ & 5 & DPA component priors & $(0.05,0.10,0.15,0.70)$  \\
Max model length & 262,144 & Signal floor $\gamma$ & 0.02\\
Max prompt/response length & 3,000 / 2,048
&Std. floor $\epsilon$ & 0.02 \\

\bottomrule
\end{tabular}
\end{table*}

\begin{table*}[t]
\centering
\footnotesize
\setlength{\tabcolsep}{6pt}
\renewcommand\arraystretch{1.1}
\caption{Taxonomy of the $22$ virtual reasoning tools available to UrbanAtlas, grouped by the operation each tool performs. \emph{Modality} indicates which imagery a tool operates on: \emph{Both} tools apply to satellite and street-view imagery alike (with modality-adapted visual evidence), \emph{STV} tools are exclusive to street-view sequences, \emph{Cross-view} aligns satellite and street-view evidence jointly, and \emph{Generic} tools operate on non-urban imagery.}
\label{tab:tool_taxonomy}
\begin{tabular*}{\textwidth}{@{\extracolsep{\fill}}lll}
\toprule
\textbf{Category} & \textbf{Tool} & \textbf{Modality} \\
\midrule
\multirow{2}{*}{Task Parsing \& Answer Formatting}
 & \texttt{parse\_task\_context} & Both \\
 & \texttt{match\_answer\_option} & Both \\
\midrule
\multirow{3}{*}{Evidence Inspection \& Score Estimation}
 & \texttt{inspect\_stable\_urban\_evidence} & Both \\
 & \texttt{estimate\_indicator\_score} & Both \\
 & \texttt{compare\_indicator\_scores} & Both \\
\midrule
\multirow{7}{*}{Change Inference \& State Prediction}
 & \texttt{estimate\_change\_magnitude} & Both \\
 & \texttt{compare\_interval\_changes} & Both \\
 & \texttt{infer\_chronological\_order} & Both \\
 & \texttt{analyze\_observed\_temporal\_evolution} & Both \\
 & \texttt{infer\_unobserved\_temporal\_state} & Both \\
 & \texttt{match\_temporal\_candidate\_state} & Both \\
 & \texttt{estimate\_category\_change} & Both \\
\midrule
\multirow{4}{*}{Landmark Extraction \& Correspondence Verification}
 & \texttt{extract\_permanent\_landmarks} & Both \\
 & \texttt{judge\_same\_location} & Both \\
 & \texttt{analyze\_localized\_geolocation\_cues} & Both \\
 & \texttt{align\_cross\_view\_spatial\_cues} & Cross-view \\
\midrule
\multirow{4}{*}{Similarity Comparison \& Sequence Ordering}
 & \texttt{compare\_urban\_fabric\_similarity} & Both \\
 & \texttt{detect\_spatial\_outlier} & Both \\
 & \texttt{infer\_latitudinal\_order} & STV \\
 & \texttt{infer\_trajectory\_order} & STV \\
\midrule
\multirow{2}{*}{Generic Pattern Perception}
 & \texttt{analyze\_visual\_pattern} & Generic \\
 & \texttt{count\_target\_objects} & Generic \\
\bottomrule
\end{tabular*}
\end{table*}

\subsection{Detailed Generalization Results}
\label{sec:supp_generalization}

Table~\ref{tab:combined} breaks down the generalization results summarized in the main text by task category. The gains are far from uniform: they concentrate most heavily on tasks that require estimating \emph{how much} or \emph{when} a change occurred. Change-ratio estimation improves by $45.0$ points on STV ($25.0\% \to 70.0\%$) and $40.5$ points on SAT ($12.0\% \to 52.5\%$), and key-interval identification improves by $31.5$ points on STV and $19.5$ points on SAT. Tasks that reduce to a more direct comparative judgment show smaller, but still consistent gains: pairwise comparison improves by $6.0$ points on STV and $1.0$ point on SAT, and multi-image ranking by $5.0$ and $4.5$ points, respectively, since the base model already performs reasonably well on these settings even without a calibrated numeric estimate. Temporal-state verification attains the highest absolute accuracy of any task for both models, and still improves substantially on STV ($67.3\% \to 79.0\%$) and moderately on SAT ($53.0\% \to 59.0\%$). For unseen-city STV, this task contains 50 future-state and 30 intermediate-state cases, and the reported accuracy is macro-averaged over the two subtasks. This pattern is consistent with the mechanism illustrated by the case study in the main paper and the additional case study in Section~\ref{sec:appendix_case}:  the virtual-tool schema delivers its largest gains where free-form reasoning
 has to convert a verbal impression of a change into a specific magnitude or a specific interval, while still yielding smaller but consistent improvements on tasks that reduce to a more direct qualitative comparison.

Table~\ref{tab:urbanwell_dvl} breaks the two external-benchmark results down to the indicator and sub-task level. On UrbanWell, UrbanAtlas improves over the base model on $11$ of the $17$ indicators, with the largest gains on land-use mix ($30.1\% \to 37.1\%$) and NO\textsubscript{2} ($17.5\% \to 22.2\%$), and matches or trails the base model on the rest by only a small margin. On DynamicVL's CSE-QA task, UrbanAtlas is the better model on every sub-task: comparison ($26.8\% \to 27.8\%$), magnitude estimation ($21.2\% \to 25.4\%$), their aggregate ($23.9\% \to 26.6\%$), and the multiple-choice setting ($5.4\% \to 5.6\%$). Taken together with the results above, UrbanAtlas's advantage is not confined to its own evaluation format: it transfers to an independently constructed benchmark with a different indicator ontology, image source, and question format, with the largest gains again concentrated on indicators that require reasoning about the direction and magnitude of change.

\subsection{Additional Case Study}
\label{sec:appendix_case}
Figure~\ref{fig:case_london} shows a second representative case, this time on the satellite multi ranking task, where three same-year London locations -- a mixed-use district bordering a park and rail line, a block of uniform terraced housing, and a warehouse-logistics park beside a lake -- should be ranked by annual GDP (ground truth: warehouse park $<$ terraced housing $<$ mixed-use district). GPT-5.4-mini and Qwen3-VL-8B each reach a different final ranking, but both read the warehouse park's large building footprints and road infrastructure as evidence of high economic output, placing it middle or highest rather than lowest. UrbanAtlas instead scores each location independently on commercial and residential density ($8.5$, $5.5$, $3.0$ out of $10$) before comparing pairwise, rather than inferring value from a single visually salient feature, and recovers the correct ranking.
 Together with the street-view case
 in the main paper, this shows that virtual-tool reasoning's benefit is not confined to magnitude estimation: forcing an explicit, comparable score for every candidate before aggregation is a general remedy for the single-feature shortcuts that free-form reasoning consistently falls back on, across both satellite and street-view modalities.
\subsection{Manual Process Audit}
\label{sec:manual_process_audit}

To supplement the GPT-5.4-mini-based evaluation, we manually audited the
original 100 paired cases (50 satellite and 50 street-view). We inspected the
images and evaluated visual grounding, logical/numerical consistency, and
virtual-tool correctness separately from final-answer accuracy. The manual
review complements answer-level evaluation by providing a closer examination
of the reasoning process. For example, UrbanAtlas estimated a $60\%$ increase
but incorrectly claimed that $35\%$ was closer than $80.5\%$, while still
selecting the correct answer. Another GDP response passed the manual grounding
and consistency checks but predicted $+39.3\%$ against the ground-truth
$+183.8\%$, illustrating how plausible visual reasoning can still lead to an
incorrect numerical estimate. Regarding virtual-tool correctness, 93/100
UrbanAtlas traces passed the manual checks of tool selection, outputs, and
their subsequent use, while the remaining 7 were flagged for potential issues,
such as inconsistent reasoning or calculation errors. For observable reasoning
reliability, visual-grounding and logical-consistency checks passed in $98\%$
and $88\%$ of UrbanAtlas responses. These findings provide additional human
evidence about evidence grounding and reasoning consistency.

\section{Training Details}
In the UrbanAtlas setting, we use Qwen3-VL-8B as the base model. As described in Section~\ref{sec:methods}, we optimize UrbanAtlas on the Spatio-Temporal Sensing Training Dataset using GRPO with a Dynamic Process-Aware reward, which jointly supervises structure, tool selection, intermediate reasoning, and answer accuracy through adaptive credit allocation. The model is trained for four epochs using four NVIDIA A100 80GB GPUs. We summarize the key hyperparameters in Table~\ref{tab:training_hyperparameters}.

\section{Virtual Tools and Prompts}
\subsection{Virtual Reasoning Tool Taxonomy}

UrbanAtlas is equipped with a fixed menu of $22$ virtual reasoning tools, from which the model selects and sequences a task-appropriate subset at inference time rather than using all of them by default. Table~\ref{tab:tool_taxonomy} organizes them by the reasoning operation each tool performs. \texttt{parse\_\allowbreak task\_\allowbreak context} and \texttt{match\_\allowbreak answer\_\allowbreak option} form the \emph{Task Parsing \& Answer Formatting} category and bracket every trajectory, identifying the task goal up front and mapping the derived result to the required answer format at the end. \emph{Evidence Inspection \& Score Estimation} covers tools that ground a judgment in an explicit per-image score before it is compared. \emph{Change Inference \& State Prediction} is the largest category, covering change-magnitude estimation, interval comparison, chronological ordering, and temporal-state inference and matching. \emph{Landmark Extraction \& Correspondence Verification} covers tools that establish whether two observations refer to the same physical place, within or across modalities. \emph{Similarity Comparison \& Sequence Ordering} covers tools that judge relative similarity or recover a spatial sequence among multiple images. \emph{Generic Pattern Perception} covers the two tools that operate on non-urban imagery outside the satellite/street-view setting.

\begin{figure*}[t]
    \centering
    \includegraphics[width=0.88\textwidth]{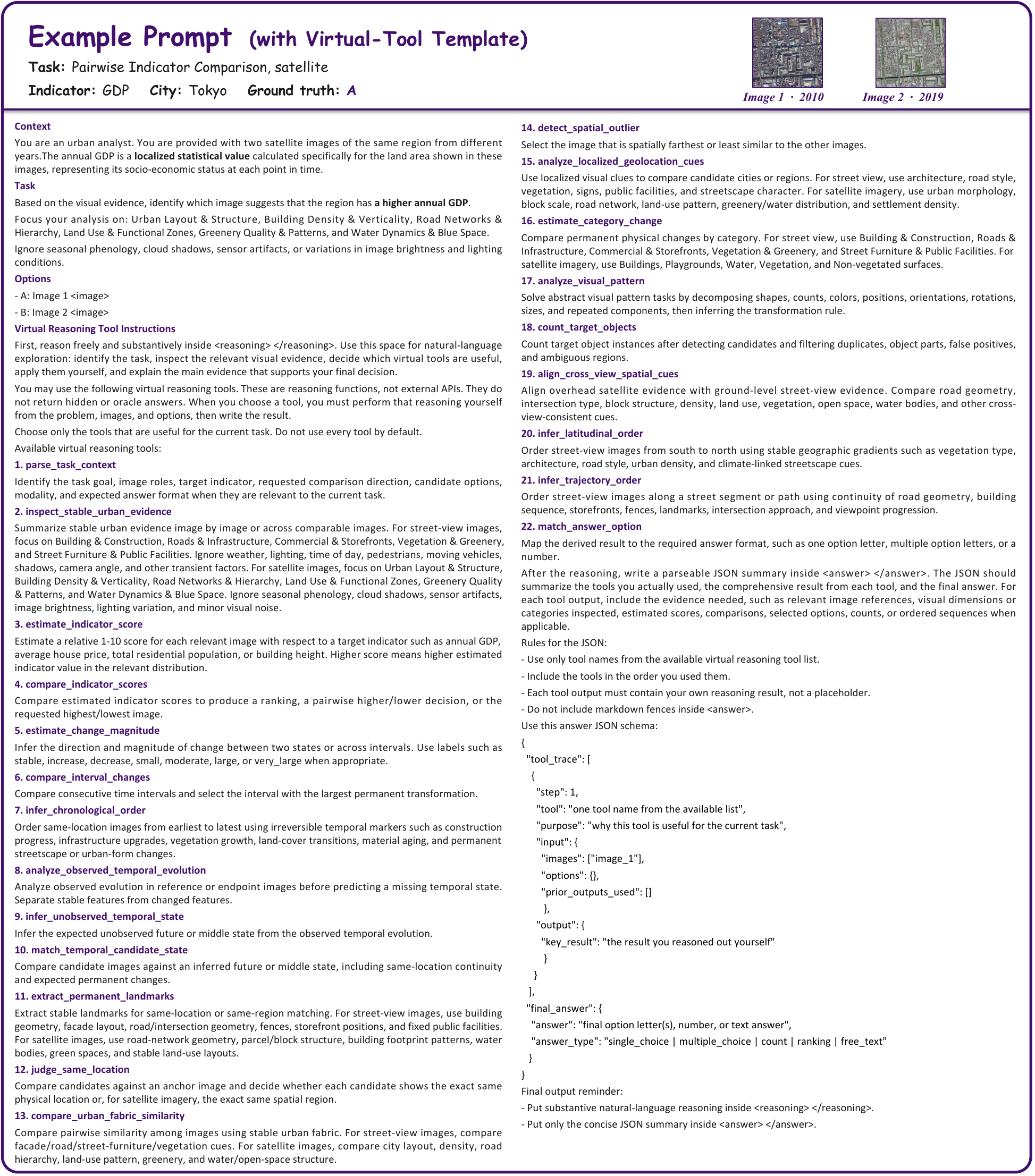}
    \caption{A complete example prompt with Virtual-Tool Template as given to the model.}
    \label{fig:prompt_template}
\end{figure*}

Most tools are modality-agnostic in name but modality-adapted in the visual evidence they operate on: $17$ of the $22$ tools apply identically to satellite and street-view imagery, with the tool description specifying which visual cues to attend to in each modality (for example, \texttt{inspect\_\allowbreak stable\_\allowbreak urban\_\allowbreak evidence} reads building density and road hierarchy in satellite images but building facades and street furniture in street-view images). Only three tools are modality-exclusive: \texttt{infer\_\allowbreak latitudinal\_\allowbreak order} and \texttt{infer\_\allowbreak trajectory\_\allowbreak order} require a sequence of street-level vantage points along a spatial path and therefore apply only to street-view imagery, while \texttt{align\_\allowbreak cross\_\allowbreak view\_\allowbreak spatial\_\allowbreak cues} explicitly operates on a satellite image and street-view candidates together. The two remaining tools, \texttt{analyze\_\allowbreak visual\_\allowbreak pattern} and \texttt{count\_\allowbreak target\_\allowbreak objects}, form the \emph{Generic Pattern Perception} category and operate on generic, non-urban imagery rather than satellite or street-view observations. Overall, this gives street-view tasks access to $20$ of the $22$ tools, satellite tasks access to $18$, and the generic-perception category its own dedicated pair.

\subsection{Detailed Prompts}

Figure~\ref{fig:prompt_template} shows one example prompt with Virtual-Tool Template, which includes task-specific context, task, and options sections, followed by the fixed virtual-tool menu and the answer JSON schema.

\end{document}